\documentclass[letterpaper]{article} 
\usepackage{aaai2027}  
\usepackage[hyphens]{url}  
\usepackage{graphicx} 
\usepackage{natbib}  
\usepackage{caption} 
\usepackage{algorithm}
\usepackage{algorithmic}
\usepackage{amsmath}
\usepackage{amsfonts}
\newtheorem{proposition}{Proposition}

\newif\ifextended \extendedtrue

\ifextended
  \newcommand{\apx}[1]{ (Appendix~\ref{#1})}
  \newcommand{\extonly}[1]{#1}
\else
  \newcommand{\apx}[1]{}
  \newcommand{\extonly}[1]{}
\fi

\ifextended
  \copyrighttext{Extended version of a paper accepted at AAAI 2027. Correspondence to \texttt{johannes.bertram@uni-tuebingen.de}}
\fi
\usepackage{newfloat}
\usepackage{listings}
\DeclareCaptionStyle{ruled}{labelfont=normalfont,labelsep=colon,strut=off} 
\floatstyle{ruled}
\newfloat{listing}{tb}{lst}{}
\floatname{listing}{Listing}

\usepackage{booktabs}

\title{Discovering Circuits by Factorizing Weight--Activation Products}
\author{
    Johannes Bertram\textsuperscript{\rm 1,\rm 2},
    Luciano Dyballa\textsuperscript{\rm 3}
}
\affiliations{
    \textsuperscript{\rm 1}Machine Learning in Science, Excellence Cluster Machine Learning, T\"ubingen AI Center, University of T\"ubingen\\
    \textsuperscript{\rm 2}ELLIS Institute T\"ubingen, \textsuperscript{\rm 3}School of Science \& Technology, IE University
}

\begin{document}

\maketitle

\begin{abstract}
Interpretability research has largely held that a network's concepts are distributed across populations of neurons rather than localized to single cells. These distributed concepts are produced by the connections between neurons, yet the field's dominant tools decompose a layer's \emph{activations}, leaving those connections---the network's actual mechanism---unexamined. We introduce \textbf{Backward Factor Tracing (BFT)}, a method that takes those connections as its object of analysis, decomposing a trained network's computation into interpretable \emph{circuits}: trees of connectivity patterns that trace a decision from the output layer back to the input.
At each layer we form an \emph{arbor matrix}, with one row per stimulus, recording each weight--activation product before it is summed into a neuron's output. We factorize it with Non-negative Matrix Factorization (NMF); the resulting factors reveal recurring patterns of co-active connections, which BFT propagates backward layer by layer to yield circuits. The method requires no reference input, no gradient computation, and no architectural modification.
From a small multilayer perceptron (MLP) to a pretrained SqueezeNet, the output-layer circuits are class-selective, and one layer back they resolve into subclasses the training never named: distinct digit sub-circuits inside a parity class, appearance-based groups inside a CIFAR-10 class.
The SqueezeNet circuits even align with coarse super-categories the classifier was never trained to produce.
We find the recovered circuits are functionally real, not factorization artifacts: pruning a circuit's weights collapses its class far faster than pruning them at random or by low factor importance, and pruning a sub-circuit degrades its own subgroup most; on the convolutional models, a per-stimulus \emph{factor fingerprint} built from the trace is more class-separable than the network's own activations.
BFT traces a network's organization through its connections, recovering not just what each layer represents but how it is built. \textbf{\ifextended Website\else Website and extended version\fi}: \textit{https://johannesbertram.github.io/Backward-Factor-Tracing/}
\end{abstract}


\section{Introduction}
\label{sec:introduction}

The meaningful units of a neural network are often not its individual neurons. A single neuron takes part in many computations at once, a property described as mixed selectivity in neuroscience \citep{rigotti2013mixed} and as multifaceted neurons \citep{nguyen2016multifaceted}, polysemanticity \citep{bolukbasi2021interpretability}, and superposition \citep{elhageToyModelsSuperposition2022} in deep networks. The concepts a network represents are therefore distributed across populations rather than localized to single cells. This has shaped the field's methods: the most widely used tools, sparse autoencoders \citep{cunninghamSparseAutoencodersFind2023} and transcoders \citep{dunefskyTranscodersFindInterpretable2024}, decompose a layer's activations into a larger, sparser, more nearly monosemantic set of features.

\begin{figure*}[t]
    \centering
    \includegraphics[width=0.92\linewidth]{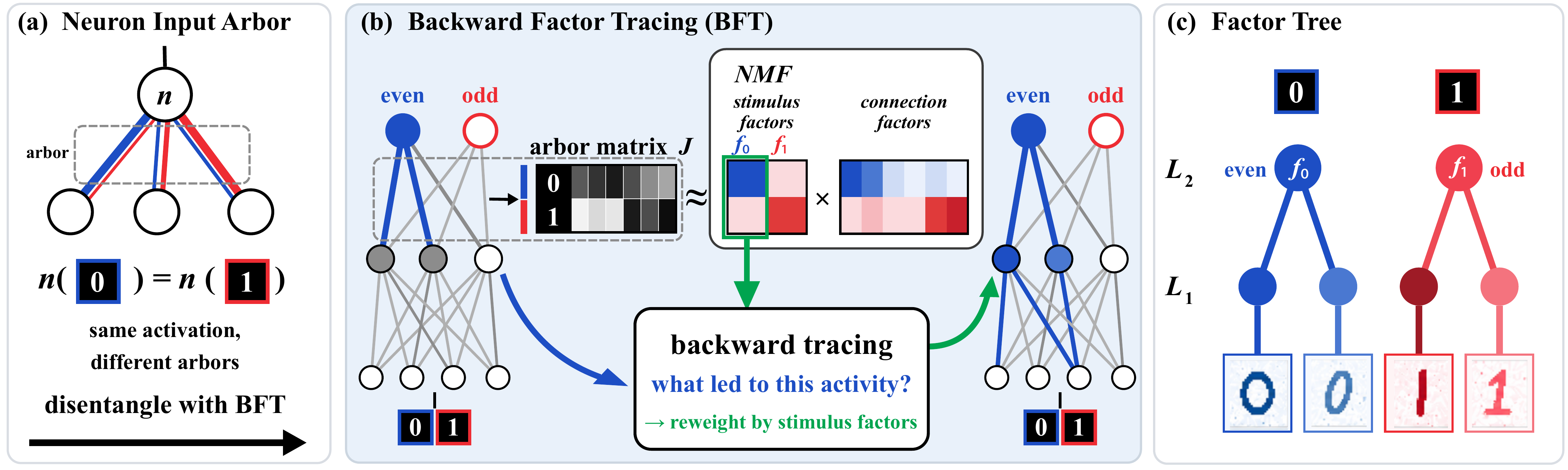}
    \caption{
    \looseness=-1
    \textbf{Backward Factor Tracing (BFT) decomposes a network into a tree of interpretable circuits.} \textbf{(a)} A neuron's activation is ambiguous---the same value can arise from different weighted inputs ($n(\texttt{0}){=}n(\texttt{1})$)---so BFT reads the neuron's \emph{arbor}, consisting of all incoming weight--activation products.
    \textbf{(b)} \textbf{BFT} builds the arbor matrix at layer $l$ and applies NMF: $J \approx W_\mathrm{stim} H_\mathrm{conn}^\top$; each component $f_k$ pairs a weighted set of connections (its connection factor) with the stimuli that drive it (its stimulus factor). To trace circuits backward, the stimulus factors reweight the population passed backward to the previous layer.
    \textbf{(c)} Repeating this backward through every layer yields a tree whose output circuits are selective to interpretable stimulus properties.}
    \label{fig:overview}
\end{figure*}

Activations, however, are the output of a computation. A neuron's activation results from its weights acting on its inputs, and because different inputs recruit different parts of the weight matrix, the same weights can implement different computations for different stimuli. A sparse autoencoder can establish that a feature is present, but not which upstream connections gave rise to it, and several tasks that motivate interpretability, such as pruning a network without harming the behaviors one wants to keep or disrupting a single unwanted behavior, require exactly that connectivity.

We therefore take the connections themselves as the primary object of analysis, in a method we call Backward Factor Tracing (BFT; Fig.~\ref{fig:overview}). In a linear layer, neuron $i$ computes $y_i = \sum_j W_{ij} a_j$, so each product $W_{ij}\, a_j$ records how much input $j$ contributed to neuron $i$; we call the collection of these products for a neuron its \emph{arbor}, after the dendritic arbor, the branching tree through which a biological neuron collects its synaptic inputs. Stacking a layer's arbors across a population of stimuli gives the \emph{arbor matrix}, which we factorize with non-negative matrix factorization (NMF) \citep{leeLearningPartsObjects1999}. The resulting factors are recurring patterns of co-active connections; propagating them backward one layer at a time yields a tree of factors linked through the stimuli that drive them, and each output-layer factor together with its subtree forms a circuit \citep{olahZoomIntroductionCircuits2020}.

A simple example illustrates what this yields. We train a small MLP to classify MNIST digits as even or odd, a deliberately heterogeneous task: the ``even'' class groups together digits as different-looking as 0 and 4. One layer before the decision, BFT finds that the ``even'' circuit divides into a 0-specific and a 4-specific sub-circuit, recovering subclasses that were never training targets. The connection factors show which weights implement each sub-circuit, and because the trace continues to the input layer, those connections can be read directly as image pixels: the strokes the network uses to identify a digit as even.

\textbf{Related work.}
Activation-based tools, such as linear probes \citep{alainUnderstandingIntermediateLayers2016}, network dissection \citep{bau2017network}, sparse autoencoders \citep{cunninghamSparseAutoencodersFind2023}, transcoders \citep{dunefskyTranscodersFindInterpretable2024}, and hierarchical semi-NMF \citep{shafran2026constructing}, treat layers independently, so the connections between them are never decomposed; concept methods such as CRAFT \citep{fel2023craft} and VCC \citep{kowal2024visual} relate activation concepts across layers, whereas BFT scores every connection. Automated circuit discovery, such as ACDC \citep{conmyAutomatedCircuitDiscovery2023}, edge attribution patching \citep{syedAttributionPatchingOutperforms2023}, and sparse feature circuits \citep{marksSparseFeatureCircuits2025}, requires repeated interventions or an auxiliary dictionary model; BFT needs only the pretrained weights and a single forward pass over a stimulus population. The arbor entries $W_{ij}a_j$ are those redistributed by layer-wise relevance propagation \citep{bachPixelWiseExplanationsNonLinear2015} and CRP \citep{achtibatAttributionMapsHumanUnderstandable2023}, which explain one prediction at a time; BFT factorizes a whole stimulus population, so the trace branches into a tree of circuits shared across stimuli. \ifextended \else The extended version contains proofs, method details, and further results.\fi

Our contributions are as follows:
\begin{itemize}
    
    \item We introduce \textbf{Backward Factor Tracing (BFT)}, which decomposes a network into class-specific \emph{circuits} by factorizing weight--activation \emph{arbor} matrices with NMF and propagating the factors backward from output to input. Unlike activation-based methods it decomposes the connections themselves, and unlike causal circuit-discovery methods it needs no interventions, no auxiliary trained model, no reference input, and no architectural change.

    \item We show the circuits expose how a class decision is assembled. On even/odd MNIST, BFT splits ``even'' into 0- and 4-specific sub-circuits that were never training targets and traces each to its input strokes; a small Vision Transformer shows the same split. On a CIFAR-10 CNN and a pretrained ImageNet SqueezeNet, output-layer circuits divide into sub-circuits for groups within a class or category (left- vs.\ right-facing horses; jeeps vs.\ race cars).

    \looseness=-1
    \item We validate that the recovered circuits are functionally real, not artifacts of the factorization. Pruning a circuit's weights in BFT-importance order collapses its class far faster than pruning its least-important weights, and on the MLPs and the CIFAR-10 CNN the collapse is class-specific. Pruning a sub-circuit degrades its own subgroup most, so the trace's weight ranking is causally involved in the decisions at both levels. On every model tested, a rank-matched factorization run on activations alone is less class-separable than the arbor version, which weights each input unit by how strongly the next layer reads it; on the convolutional models, a per-stimulus factor fingerprint assembled from the trace is more class-separable than the network's own activations.
\end{itemize}

\section{Method}

\subsection{Setup and Notation}
\label{sec:setup}

Consider a deep feedforward neural network trained on classification, with $L$ layers, where layer $L$ is the output layer. For each input stimulus $s \in \mathcal{S}$, layer $l$ ($1 \le l \le L$) has activations $\mathbf{a}^l_s$ and incoming weights $W^l \in \mathbb{R}^{n_l \times n_{l-1}}$, so that $\mathbf{a}^l_s = \sigma(W^l \mathbf{a}^{l-1}_s)$ for an activation function $\sigma$.\footnote{We leave out the bias: it is not a weight--activation product and is the same for every stimulus. Its effect remains in the next layer's input, and the reconstruction test adds it back \apx{appx:eval}.}

The pre-activation of neuron $i$ is the sum $\sum_j W^l_{ij}\, a^{l-1}_{s,j}$ of individual weight--activation products. Summation loses which products produced an activation. The arbor keeps them \emph{before} the sum, so that the separate computations a poly\-semantic neuron combines can be factorized.
Row $i$ of the matrix
\begin{equation}\label{eq:arbor}
(J^s_l)_{ij} = W^l_{ij}\, a^{l-1}_{s,j}, \qquad J^s_l \in \mathbb{R}^{n_l \times n_{l-1}}
\end{equation}
is the \emph{arbor} of neuron $i$ for stimulus $s$. Flattening each $J^s_l$ and stacking over the $S$ stimuli gives the \emph{arbor matrix}
\begin{equation}
J_l \in \mathbb{R}^{S \times (n_l n_{l-1})}, \qquad J_l[s,(i,j)] = W^l_{ij}\, a^{l-1}_{s,j},
\end{equation}
where each row is one stimulus and each column one weight--input pair.\footnote{The matrix actually factorized at each node is a reweighted, normalized version of $J_l$; see §\ref{sec:backward}\ifextended{} and Appendix~\ref{appx:arbor}\fi.}
Convolutional and attention layers are reduced to the same form via a per-layer map $\phi$ \apx{appx:arbor}.

\subsection{Factorization and Rank Selection}
\label{sec:nmf}

We factorize the arbor matrix with mini-batch NMF, which requires non-negative input. Arbor entries, however, carry meaningful signs: a negative entry marks an input that suppresses its target neuron. So we split $J_l$ into $J_l^+ = [J_l]_+$ and $J_l^- = [-J_l]_+$, and factorize both independently:
\begin{equation}
    J_l^{+/-} \approx W^{+/-}_\mathrm{stim} {H^{+/-}_\mathrm{conn}}^\top.
\end{equation}

\looseness=-1
We drop the superscript when referring to the positive factorization, which is the one the trace will follow. The inhibitory factorization enters the reconstruction and the pruning scores but is not traced \apx{appx:arbor}. Here column $k$ of $W_\mathrm{stim} \in \mathbb{R}^{S \times K}$ is the \emph{stimulus factor} $W_\mathrm{stim}[:,k]$, giving each stimulus's loading on factor $k$ (its coefficient in the factorization), and column $k$ of $H_\mathrm{conn} \in \mathbb{R}^{(n_l n_{l-1}) \times K}$
is the \emph{connection factor} $H_\mathrm{conn}[:,k]$, giving each weight--input pair's participation in that factor.
We refer to the pair as the $k$th \emph{component}, normalize both factors to unit $\ell_2$ norm, and record the product of their original norms as $\lambda_k$, the \emph{informativity} of the component. The factorization then reads $J_l \approx W_\mathrm{stim} \Lambda H_\mathrm{conn}^\top$ with
$\Lambda = \mathrm{diag}(\lambda_1,\dots,\lambda_K)$, much as a singular value carries the magnitude of a rank-1 term in the SVD. Components are ordered by decreasing $\lambda_k$, which defines the dominant component at a layer and is what the branch selection of §\ref{sec:backward} indexes.
For non-negative layer inputs, the NMF of $J_l^+$ has the same optimal stimulus factors and informativities as an NMF of the inputs alone in which each input unit is scaled by the norm of its outgoing positive weights (proof in \ifextended Proposition~\ref{prop:scaled}, Appendix~\ref{appx:prop}\else the extended version\fi). The weights therefore enter the factorization through this scaling and through $H_\mathrm{conn}$, which assigns a score to every connection.
We select rank $K$ per layer from the $\lambda$ spectrum and reconstruction error rather than fixing it \apx{appx:rank}; the per-layer bounds $k_\mathrm{max}$ are themselves selected by a held-out reconstruction sweep that uses labels only to stratify the split \apx{appx:rank-sweep}. 

\subsection{Backward Propagation and Branching}
\label{sec:backward}

BFT turns single-layer factorizations into a connected trace by choosing, for each component at layer $l$, which stimuli should drive the factorization at layer $l-1$. Let $\tilde{w}_{s,k} = \lambda_k^{3/2}\,W_\mathrm{stim}[s,k]$ be the informativity-weighted loading of stimulus $s$ on factor $k$ (Appendix~\ref{appx:backward} explains the exponent). When tracing factor $k^*$ into layer $l-1$ we pass a vector of stimulus relative contributions:
\begin{equation}\label{eq:norm-loadings}
  \boldsymbol{\pi}^{l-1}[s] = \frac{\tilde{w}_{s,k^*}}{\displaystyle\sum_{k'} \tilde{w}_{s,k'} + \varepsilon} \in [0,1],
\end{equation}
\looseness=-1
where $\varepsilon$ is a small constant for numerical stability.
Because the denominator sums over all factors at the layer, $\boldsymbol{\pi}^{l-1}[s]$ measures how selective stimulus $s$ is for factor $k^*$, rather than how strongly it participates in absolute terms: a stimulus that contributes to every factor at the layer is passed down with little weight.
At the child node, $\boldsymbol{\pi}^{l-1}$ scales the rows of the arbor matrix before factorization, so that the stimuli most selective for $k^*$ dominate the components recovered at layer $l-1$. Stimuli whose weight falls below the $\tau$-quantile of $\boldsymbol{\pi}^{l-1}$ are dropped.

The trace starts at the output layer with $\boldsymbol{\pi}^L = \mathbf{1}$ (all stimuli contributing equally) and recurses toward the input. At each layer $l$ it follows the top $B_l$ factors, creating one child node per factor followed. Each node is identified by the path $\mathbf{p}$
of factor indices taken from the root, so that a node at layer $l$ is named by the sequence of choices that reached it.
A run is therefore specified by a branch vector $B = [B_1, \dots, B_L]$ and per-layer rank bounds $k^l_\mathrm{max}$, which together control the granularity of the resulting circuits; the rank bounds are selected by the held-out criterion of §\ref{sec:nmf} and the branch vector by structural constraints. Algorithm~\ref{alg:bft} states the complete procedure.

\textbf{Terminology.} A \emph{node} is one factorization and a \emph{component} one of its factor pairs. A component at layer $l-1$ is \emph{connected} to the component at layer $l$ on whose stimulus weights $\boldsymbol{\pi}^{l-1}$ its node was factorized. A \emph{circuit} is an output-layer component together with the components connected below it, recursively, and a \emph{sub-circuit} is any component of a circuit together with the components connected below it. §\ref{sec:even-odd} tests whether a child's weights drive its parent.

\begin{algorithm}[t]
\caption{\textsc{BFT} --- Backward Factor Tracing}
\label{alg:bft}
\begin{algorithmic}[1]
\REQUIRE weights $\{W^l\}$, layer inputs $\{\mathbf{a}^{l-1}_s\}$, branches $\{B_l\}$, rank bounds $\{k^l_\mathrm{max}\}$, quantile $\tau$
\ENSURE circuit tree rooted at output layer $L$, each node labeled by its path $\mathbf{p}$
\STATE \textbf{function} \textsc{Trace}$(l,\ \boldsymbol{\pi},\ \mathbf{p})$
\STATE $J \leftarrow$ layer-$l$ arbor, reweighted by $\boldsymbol{\pi}$ and $\tau$-gated \COMMENT{§\ref{sec:backward}}
\STATE $(W_\mathrm{stim}, H_\mathrm{conn}, \boldsymbol{\lambda}, K^*) \leftarrow \textsc{AutoNMF}(J, k^l_\mathrm{max})$ \COMMENT{$\pm$}
\STATE $\nu \leftarrow$ node storing $\mathbf{p}$, $W^l$, and both factorizations
\IF{$l > 1$}
    \FOR{$k = 0$ \TO $\min(B_l, K^*) - 1$}
        \STATE $\boldsymbol{\pi}' \leftarrow$ normalized loadings on factor $k$ \COMMENT{Eq.~\ref{eq:norm-loadings}}
        \STATE add \textsc{Trace}$(l-1,\ \boldsymbol{\pi}',\ \mathbf{p} \mathbin\| [k])$ to children of $\nu$
    \ENDFOR
\ENDIF
\STATE \textbf{return} $\nu$
\STATE \textbf{run} \textsc{Trace}$(L,\ \mathbf{1},\ [\,])$
\end{algorithmic}
\end{algorithm}

\begin{figure*}[t]
    \centering
    \includegraphics[width=\linewidth]{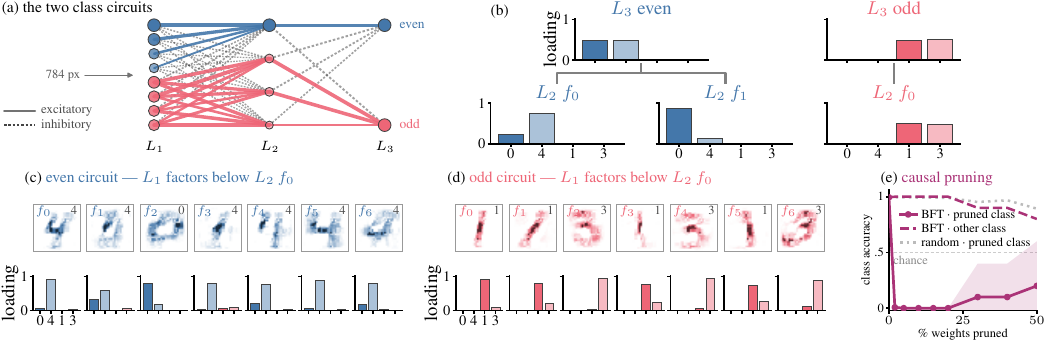}
    \caption{
    \looseness=-1
    \textbf{Two near-disjoint class circuits in the 8$\times$4$\times$2 even/odd MLP, refining into digit-selective factors toward the input.} 
    \textbf{(a)} Both circuits in one graph (node area $\propto$ loading, units grouped by circuit; solid excitatory, dashed inhibitory).\extonly{ They use largely disjoint $L_1$ units (Appendix Fig.~\ref{fig:figA}c).}
    \textbf{(b)} Per-digit loading of the $L_3$ and $L_2$ factors. \textbf{(c,~d)} Pixel arbor and per-digit loading of the four $L_1$ factors below each circuit's $L_2\,f_0$ (bold marks the digit each loads most). 
    \textbf{(e)} Pruning a circuit's weights by BFT importance \apx{appx:validation} drops its class to near zero within a few percent, leaves the other class intact, and falls well below random pruning at matched sparsity (shaded: spread over seeds and classes).}
    \label{fig:fig2}
\end{figure*}

\subsection{Factor Fingerprints}
\label{sec:fingerprint-def}

A single node describes one position in the circuit hierarchy; the tree as a whole describes how a stimulus is routed through the network. We summarize that routing per stimulus by concatenating its excitatory loadings $W_\mathrm{stim}$ over the tree's \emph{top two levels}---the output-layer node and its child nodes---ordered by path $\mathbf{p}$ (only the positive factorization enters the fingerprint, matching the excitatory arbor that the trace follows; the stored loadings carry the $\sqrt{\lambda}$ scaling\ifextended{} of Appendix~\ref{appx:backward}\fi, so each component's loadings are scaled by $\sqrt{\lambda_k}$; a stimulus gated out at a node by the $\tau$-quantile receives zero loading in that node's columns):
\begin{equation}
  \mathbf{f}_s = \bigl[\, W^{(1)}_\mathrm{stim}[s,:] \;\|\; W^{(2)}_\mathrm{stim}[s,:] \;\|\; \cdots \,\bigr] \in \mathbb{R}^{\sum_i K_i},
\end{equation}
where $K_i$ is the selected rank of node $i$ and the sum runs over the nodes of those two levels. We call $\mathbf{f}_s$ the \emph{factor fingerprint} of stimulus $s$: a representation of a stimulus in terms of the computation the network performs on it.

We fit a single tree per model; all circuit, purity, and pruning analyses use the full tree, and the fingerprint reads only its top two levels, because deeper, weakly class-specific nodes dilute the class structure \apx{appx:rank-sweep}; a fitted tree projects new stimuli into the same factor space without refitting \apx{appx:nnls}.

\section{Results}

\subsection{MNIST Even/Odd: 8$\times$4$\times$2 MLP}
\label{sec:even-odd}

\textbf{Setup.}
A 3-layer MLP (784 $\to$ 8 $\to$ 4 $\to$ 2, sigmoid) trained on even/odd classification of the digits $\{0,1,3,4\}$.
With 8 units in $L_1$, 4 in $L_2$, a binary output, and only four digit classes, the entire trace can be inspected by eye, which is why we begin here.\extonly{ Hyperparameters are given in Appendix~\ref{appx:hyperparams}.}

\textsc{BFT} recovers one circuit per class, each recruiting a nearly disjoint set of $L_1$ units and each driving its own logit while suppressing the other (Fig.~\ref{fig:fig2}a). Neither circuit is a single pathway. One layer before the decision, the even circuit separates into a component that loads on 4 and a component that loads on 0 (Fig.~\ref{fig:fig2}b), which the output layer combines; the odd circuit stays undivided at $L_2$ and separates into 1- and 3-selective components one layer further back.

\begin{figure}[t]
    \centering
    \includegraphics[width=\columnwidth]{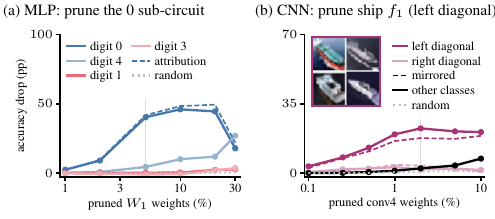}
    \caption{\textbf{Pruning a sub-circuit degrades its stimuli.} \textbf{(a)} $8\!\times\!4\!\times\!2$ MLP: accuracy drop per digit after pruning the input-layer weights ranked by the 0-selective factors of the even circuit, against the fraction pruned (dashed: the 0s under a digit-supervised attribution ranking; dotted: random pruning; grey line: $5\%$). \textbf{(b)} CIFAR-10 CNN: accuracy drop on left- and right-oriented held-out ships and on the other classes after pruning conv4 weights ranked by the left-diagonal sub-circuit $f_1$ of a ship circuit (dashed: the other group's images mirrored, which then have this group's orientation; inset: the sub-circuit's strongest stimuli; grey line: $2\%$).\extonly{ The other sub-circuits, some of them less selective, are in Appendix~\ref{appx:subcircuit}.}}
    \label{fig:subcircuits}
\end{figure}

The network never received digit labels, so it formed this substructure without them, and the trace recovered it without them as well. Because the trace continues to the input layer, each component can be read as an image, and the components below the even circuit are the strokes of a 4 and of a 0 (Fig.~\ref{fig:fig2}c,d). The same tendency holds quantitatively: the further back the trace goes, the more nearly each component belongs to a single digit. An activation-based decomposition at matched rank recovers the same parity split \apx{appx:validation}, but it assigns no score to individual weights, so it cannot show which connections implement each sub-circuit.
And we causally confirm the recovered weights are the ones the network actually uses: pruning a circuit's weights in order of BFT importance collapses that circuit's class after pruning only a few percent of its weights while leaving the other class intact, and faster than random pruning at matched sparsity in all ten seed--class pairs (Fig.~\ref{fig:fig2}e; with the five seeds as the unit, $p = 0.0625$, the smallest value five seeds allow\extonly{; Appendix~\ref{appx:stats}}). Below the class level, pruning $5\%$ of the input-layer weights ranked by the 0-selective factors costs $40$ percentage points (pp) of accuracy on 0s and $4$ pp on 4s (Fig.~\ref{fig:subcircuits}a); a ranking by digit-supervised attribution, which requires the digit labels that the trace never sees, is no more selective ($42$ and $8$ pp). Pruning the $1\%$ of input-layer weights that an $L_1$ component ranks highest removes $37\%$ of the output of the $L_2$ component it is connected to, against under $1\%$ for random weights, so the links between layers are causal\extonly{ (Appendices~\ref{appx:subcircuit} and~\ref{appx:links})}.

\looseness=-1
The same un-pooling holds across architectures: on a TinyViT trained on a ten-digit even/odd task, the output splits into circuits that are dominated by one parity and that un-pool one layer back, as in the MLP\extonly{ (Appendix Fig.~\ref{fig:figG})}. It also holds on the harder ten-way digit task, where a 40$\times$20$\times$10 MLP factorizes into overlapping output circuits, and tracing one toward the pixels un-pools it into digit-specific factors\extonly{ (Appendix Fig.~\ref{fig:figB})}.

\begin{figure*}[t]
    \centering
    \includegraphics[width=\linewidth]{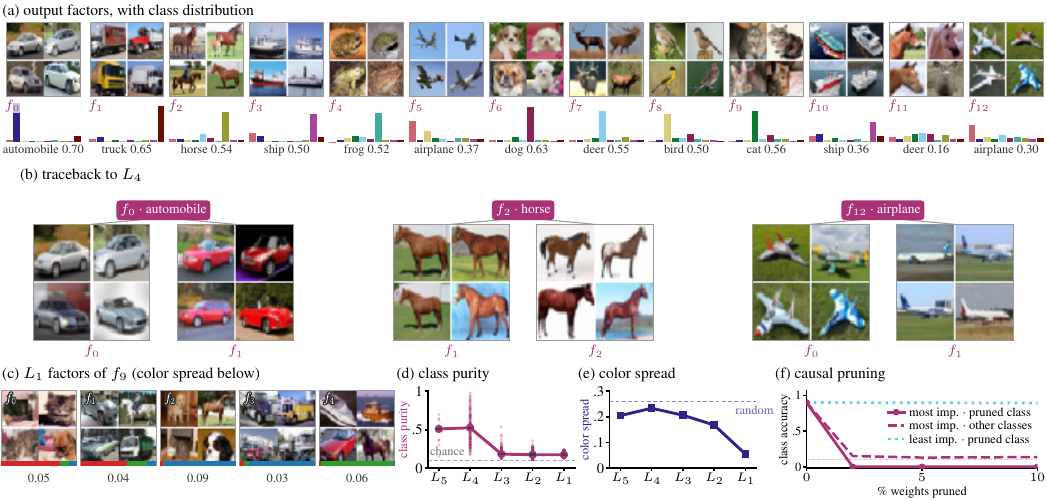}
    \caption{
    \looseness=-1
    \textbf{CIFAR-10 CNN circuits.}
    \textbf{(a)} Output-layer factors concentrate on a single class: their four strongest stimuli are visually consistent and their class distribution (bars, common scale) piles onto one class (the two weakest, $f_{11}$ and $f_{12}$, are mixed).
    \textbf{(b)} Three factors traced one layer back to $L_4$, each into two sub-factors holding near-disjoint appearance groups (silver vs red cars; left- vs right-facing horses; airplanes on grass vs against the sky\extonly{; eight of the thirteen circuits in Appendix Fig.~\ref{fig:figE})}.
    \textbf{(c)} At $L_1$ the factors are color channels (bottom strip: RGB input arbor, number below: color spread), the same five in all circuits (best-match cosine $0.97$).
    \textbf{(d)} $\lambda$-weighted class purity falls from $0.52$ at $L_4$ to $0.17$--$0.19$ (chance $0.10$; error bars: $95\%$ bootstrap CIs; output-layer purity above all 2{,}000 shuffled-label draws, $p<0.001$),
    \textbf{(e)} while the most active stimuli grow more color-coherent.
    \textbf{(f)} Pruning a circuit's weights by BFT importance drops its class faster than the other classes, and far faster than pruning its least-important weights (shaded: spread over classes).}
    \label{fig:fig3}
\end{figure*}

\begin{figure*}[t]
    \centering
    \includegraphics[width=\linewidth]{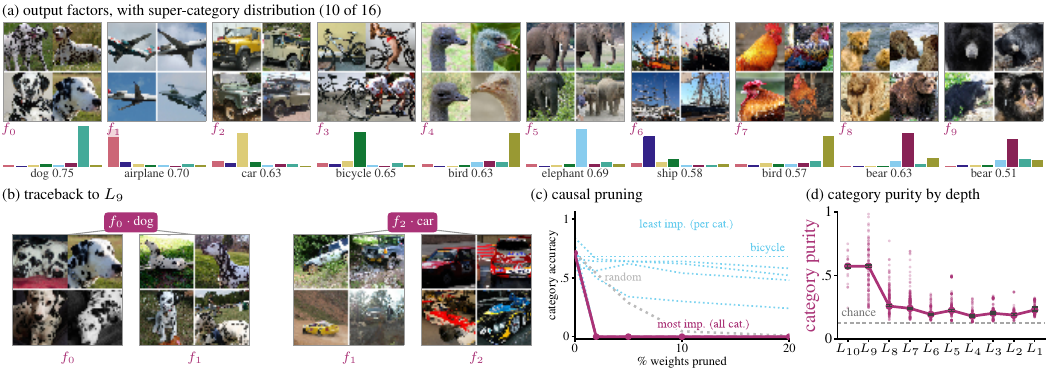}
    \caption{
    \looseness=-1
    \textbf{ImageNet-pretrained SqueezeNet circuits.}
    \textbf{(a)} Output-layer factors concentrate on a single super-category: four strongest validation images and category weights of the 10 strongest of 16 factors\extonly{ (Appendix Fig.~\ref{fig:figN} shows eight of the sixteen circuits; all are on the project page)}.
    \textbf{(b)} Their strongest sub-factors at $L_9$ separate groups \emph{within} the super-category: dogs by scene (close-ups vs amid grass), cars into the category's two ImageNet classes (jeep vs race car).
    \textbf{(c)} Pruning the spine's weights by BFT importance for one category collapses \emph{all} categories at the smallest fraction (solid and dashed coincide at zero), far more than random pruning of the same pool (dotted grey) or the least-important end of the ranking (dotted, one line per category).
    \textbf{(d)} Category purity falls from $0.57$ at the classifier to $0.18$--$0.26$ below $L_9$ (chance $0.125$; $95\%$ stimulus-bootstrap CIs; output-layer purity above a shuffled-label null, $p<0.001$).}
    \label{fig:fig8}
\end{figure*}

\subsection{CIFAR-10: A Small CNN}
\label{sec:cifar}

\textbf{Setup.}
A five-layer convolutional network (four $3\times3$ conv blocks, $3\to32\to64\to128\to256$ channels, then global average pooling and a linear classifier) trained on CIFAR-10\apx{appx:populations}. \textsc{BFT} traces all five weight layers.

At the output layer the recovered components align with the ten classes without supervision: most concentrate on a single class, and their most strongly loading stimuli are visually consistent, e.g., the automobile component loads on cars and the horse component on horses (Fig.~\ref{fig:fig3}a). One layer back, each class component separates into sub-components that hold nearly disjoint groups of stimuli (Fig.~\ref{fig:fig3}b): within-class distinctions that the training labels never specify, such as silver versus red cars, left- versus right-facing horses---which simultaneously split by grass versus white background---and airplanes on grass versus against the sky. The full trace recovers finer splits still, e.g. trucks versus fire engines\extonly{ (Appendix Fig.~\ref{fig:figE})}. These circuits are causal, not merely descriptive: pruning a circuit's weights in BFT-importance order degrades its own class faster than the others, and far faster than pruning its least-important weights at matched sparsity (Fig.~\ref{fig:fig3}f). A mirror test, which needs no labels, identifies orientation sub-circuits in the horse and ship circuits as pairs of conv4 sub-circuits whose loadings swap when the images are mirrored. Pruning $2\%$ of conv4 weights ranked by the ship's left-diagonal sub-circuit costs $23$ pp on left- and $2$ pp on right-oriented held-out ships, and $2$ pp on the other classes; on the mirrored images the effect reverses ($4$ and $18$ pp; Fig.~\ref{fig:subcircuits}b). Unlike supervised attribution methods, BFT can therefore isolate these orientation sub-circuits even though CIFAR-10 has no orientation labels.

Toward the input, the trace stops being class-specific. Class purity is high at the classifier and falls sharply below conv4 ($\lambda$-weighted purity $0.52$ at conv4, CI $[0.52,0.53]$, down to $0.17$--$0.19$ by the early layers against a $0.10$ chance rate; Fig.~\ref{fig:fig3}d).
By conv1 the components are shared across all ten class circuits and become color-specific (Fig.~\ref{fig:fig3}c). BFT thus recovers, unsupervised and given no information about layer depth, the familiar organization in which early layers compute generic features reused across classes.


\subsection{ImageNet: Pretrained SqueezeNet}
\label{sec:imagenet}

\textbf{Setup.}
We apply \textsc{BFT} to a pretrained SqueezeNet 1.1 without fine-tuning,
tracing ten of its convolutional layers\apx{appx:models}. The 1000-way output is grouped into eight super-categories modeled on those of \citet{geirhos2018generalisation}; to have ground-truth subclasses, we trace two ImageNet classes from each. The trace is run over the correctly classified validation images of these $16$ classes\apx{appx:populations}.

A stronger test than CIFAR-10, where the components could reflect the training labels, is whether they align with a grouping the network was never trained to produce.
The classifier was trained to separate the 1000 fine-grained ImageNet classes, never the eight super-categories. Nonetheless, the components recovered at the output layer often align with the super-categories without supervision, and their most strongly loading validation images are visually consistent within a category, e.g., the bear component loads on bears and the elephant component on elephants (Fig.~\ref{fig:fig8}a). Most output components map to one category (category share $0.41$--$0.75$ for $15$ of the $16$\extonly{; Appendix~\ref{appx:classmix}}), though six of the eight categories attract more than one component. The fact that the coarse grouping surfaces at the output, unprompted, shows that it was already present in the weights the fine-grained task produced. Some components are selective for one of their category's two classes (one dog component for dalmatians, another for Chihuahuas) and would look pure under any grouping of the classes, but the true grouping is purer than every other pairing of the 16 classes ($p<10^{-6}$\extonly{; Appendix~\ref{appx:classmix}}). On $1{,}356$ held-out validation images, with no confidence filter, the frozen tree names the category for $71.1\%$, against $76.5\%$ for the network's own predictions ($93.9\%$ on the traced images, chance $12.5\%$). On the $256$ misclassified held-out images of the traced classes, the tree names the category for $71.1\%$ as well ($182$ images), while the network's prediction falls in the right category for only $35\%$\apx{appx:heldout}.

One module back, each super-category circuit separates into sub-components that hold groups \emph{within} the category and rarely across it: the dog circuit splits by scene (close-up dogs vs dogs shown amid more grass), and the car circuit splits into the category's two ImageNet classes, jeep and race car (Fig.~\ref{fig:fig8}b)\extonly{; airplane views and ship types appear in the gallery (Appendix Fig.~\ref{fig:figN})}. As on CIFAR-10, category specificity falls toward the input ($\lambda$-weighted purity $0.57$ near the classifier, CI $[0.56,0.59]$, dropping to $0.18$--$0.26$ in the earlier modules against a $0.125$ chance rate; Fig.~\ref{fig:fig8}d), as the recovered components come to describe low-level features shared across categories.

The trace's importance ranking is causal at this scale too: pruning the weights BFT ranks most important for one category collapses \emph{every} category at the smallest fraction ($2\%$), removing far more accuracy than random pruning of the same pool (target-drop AUC, Wilcoxon $p=.008$) and than the ranking's own least-important end (paired $t$-test $p=.014$; three of the eight differences are exactly zero, so an exact Wilcoxon test cannot go below $p=.0625$), which spares five of the eight categories through the full sweep\extonly{ (Fig.~\ref{fig:fig8}c; Appendix~\ref{appx:validation})}.\extonly{ The full trace and one circuit followed to the pixels are given in Appendix Fig.~\ref{fig:figN}.}

\subsection{Factor Trees and Fingerprints}
\label{sec:fingerprints}

Collecting stimulus loadings across the tree's top two levels (§\ref{sec:fingerprint-def}) gives the \emph{factor fingerprint}: a vector that records how the network routes a given stimulus through its circuits. The fingerprint carries class structure, with each class loading most strongly on the components of its own circuit. On both convolutional models it is also more class-separable than the network's penultimate activations, each compared at its native dimension (cosine silhouette $0.67$ against $0.36$ on CIFAR-10, $0.43$ against $0.21$ on ImageNet). The same pipeline run on activations alone, matched node for node at the same rank, is less separable on every one of the five models (one-sided Wilcoxon $p=0.031$). As stated in §\ref{sec:nmf}, the arbor differs from the activations mainly in weighting each input unit by how strongly the next layer reads it, which we expect to be the main source of the gain.\extonly{ Appendix~\ref{appx:fingerprints} gives the figure (Appendix Fig.~\ref{fig:fig4}), the dimension-matched comparison, and the two small models on which that comparison inverts (even/odd MLP) or ties (TinyViT).}

\section{Discussion}
\label{sec:discussion}

\textbf{Do the circuits mean anything?}
Four independent signs indicate that the circuits are real structure in the network. First, the output-layer circuits align with classes, and on ImageNet with coarse categories that were never trained targets. Second, on the convolutional models their class-specificity falls in an orderly way from output to input, which a decomposition fitting arbitrary structure would have no reason to do; in the MLPs it rises toward the input instead, in part because the stimulus gate $\tau$ sets the purity of deep factors\apx{appx:tau}. Third, on every model the arbor factorization out-separates the rank-matched pipeline run on activations alone, and on the convolutional models the fingerprint is more class-separable than the network's own activations. Fourth, pruning a circuit's weights in BFT-importance order collapses its class far faster than pruning its least-important weights on every pruned model, so the circuits are causally involved in the decisions they align with.

\textbf{What the connections add.}
The connections show which weights implement each sub-circuit. The connection factors score every weight, which an activation-space method cannot do, and the pruning tests show that these scores pick out the weights behind each class and subgroup. Where the sub-circuits of a class separate cleanly, as for 0s and left-diagonal ships, this allows targeted pruning of one subgroup.
This is the distinction the method was built for---knowing \emph{what} a layer represents against knowing \emph{how} it is put together---and it is the half that activation dictionaries, by construction, leave out. This is the artificial counterpart of a fact about real neurons: a cell's selectivity is shaped by how its inputs are arranged across the dendritic arbor, structure that the summed somatic response alone does not reveal \citep{wilson2016orientation}. The two views are complementary: BFT needs an input basis at each layer, and SAE features could supply it, letting a trace run over monosemantic inputs rather than raw neurons. The fingerprint can also flag synthetic out-of-distribution inputs, which receive nearly identical fingerprints on all five models\extonly{ (Appendix Fig.~\ref{fig:figfp-ood})}.

\label{sec:limitations}
\textbf{Limitations.}
Our causal evidence weakens with scale. Importance-ordered pruning is class-specific on the MLPs and the CIFAR CNN, with collateral damage at ten classes. On the ImageNet classifier pruning one category's circuit collapses every category at once (Fig.~\ref{fig:fig8}c), most likely through the shared squeeze spine; the ranking still orders the damage far above random pruning, so necessity holds at scale even though class-specific necessity is not shown. Among importance rankings\apx{appx:baselines}, BFT is far more class-specific than weight magnitude and about as specific as weight $\times$ activation. Relevance (LRP) attributions of the target logit, and gradient (Taylor) attributions on the CNN, isolate a class better within single layers, but they score weights for one logit at a time, whereas BFT's factors are shared across classes and identify the sub-circuits and stimuli behind each weight. The causal link between layers is weak in the digit MLP and strong in the even/odd MLP and the CNN\apx{appx:links}.
The circuits also depend on the stimulus population: a different ensemble yields different factors, so the decomposition is relative to a chosen set of inputs. On ImageNet, the tree traced on two classes per category still names the category for $71\%$ of held-out images, but for only $42\%$ of the untraced dog breeds\apx{appx:heldout}. 
The arbor matrix has $N \times (d_\mathrm{out} \cdot d_\mathrm{in})$ entries per layer ($N=2{,}000$ samples, $d_\mathrm{out}{=}d_\mathrm{in}{=}1{,}024$ gives ${\sim}2\times10^9$ entries), so the widest layers may need spatial pooling or random projection approximations that discard information, though we reach ImageNet without random projection.

\textbf{Architecture and scope.}
The spatial average pooling of convolutional layers\apx{appx:conv-arbor} discards receptive-field position, so two filters that respond to the same feature at different locations become indistinguishable. On the ViT, the attention pattern is treated as fixed and the query--key operation is not factorized\apx{appx:attn-arbor}. The backward step assumes a sequential chain of layers and does not yet handle residual or recurrent connections. Our validation is limited to image classification; extending it to regression or language modeling would test its generality.

\textbf{A prediction.}
Because BFT shows how a network assembles its classes, it says something about how they should break. Some classes rest on two sub-circuits feeding one output, such as the CIFAR-10 horse circuit that pools left- with right-facing horses (Fig.~\ref{fig:fig3}b). Such classes should be more fragile, since an input that resembles neither sub-group, such as a horse seen head-on, should be misclassified more readily, and this prediction can be tested against a network's errors.
\par\vfill 

\section*{Acknowledgments}

The authors would like to acknowledge the following funding sources: LD was supported by the European Union's Marie Sk\l{}odowska-Curie Action under grant agreement no. 101207931. JB is member of the International Max Planck Research School for Intelligent Systems (IMPRS-IS). This work was supported by the German Research Foundation (DFG) through Germany’s Excellence Strategy (EXC-Number 2064/1, PN 390727645) and SFB1233 (PN 276693517), and the European Union (ERC, DeepCoMechTome, 101089288). 

\bibliography{aaai2027}

\ifextended
\appendix
\clearpage
\section{Extended Related Work}
\label{appx:related}

\paragraph{Decomposing activations.}
The dominant approach to interpretability characterizes \emph{what} a layer encodes. Linear probes~\citep{alainUnderstandingIntermediateLayers2016}, network dissection \citep{bau2017network}, and feature visualization \citep{olahFeatureVisualization2017} interrogate individual units. Because superposition allows a layer to encode more features than it has neurons \citep{elhageToyModelsSuperposition2022}, sparse dictionary learning has largely displaced them, first applied to transformer activations by \citet{yun2021transformer} and now dominated by sparse autoencoders, which recover monosemantic directions from activations \citep{cunninghamSparseAutoencodersFind2023}, extending classical sparse coding \citep{olshausen1997sparse}. Closest to our method, \citet{shafran2026constructing} also build a hierarchy of semi-NMF factors, but factorize MLP activations rather than the connections that produce them. All of this work operates on activations alone and treats each layer independently, so the weights linking one layer's features to the next are never part of the object being decomposed. Our arbor makes that link the primary unit of analysis. The approaches are complementary rather than competing: SAE features could plausibly define the input basis on which an arbor is built.

\paragraph{Circuit discovery.}
The circuit framing, i.e., sparse subnetworks of neurons and weights that implement an identifiable computation, originates in manual reverse-engineering of vision models \citep{olahZoomIntroductionCircuits2020} and transformers \citep{elhage2021mathematical, wangInterpretabilityWildCircuit2022}; see \citet{bereskaMechanisticInterpretabilityAI2024} for a survey. Automating this search is an active area: ACDC \citep{conmyAutomatedCircuitDiscovery2023} prunes a computational graph by repeated activation patching; edge attribution patching \citep{syedAttributionPatchingOutperforms2023} replaces those interventions with a linear gradient approximation for tractability; sparse feature circuits \citep{marksSparseFeatureCircuits2025} build causal graphs over sparse-autoencoder features; and transcoders \citep{dunefskyTranscodersFindInterpretable2024} replace MLP sublayers with sparse approximations, from which attribution graphs over an individual prompt can be read off directly \citep{ameisen2025circuit}. Each requires either repeated forward or backward passes for causal interventions, or an auxiliary dictionary model trained on the network's activations. BFT requires neither: the arbor matrix is a deterministic function of weights and activations already present in a trained model, and the circuit emerges from factorizing it. The trade-off is that our circuits are correlational by construction, so we validate them causally post hoc (Appendix~\ref{appx:eval}).

\paragraph{Weights and weight--activation products.}
Comparatively little work takes weights as the primary object. \citet{vossVisualizingWeights2021} argue for reading circuits directly off weight matrices, and bilinear MLPs \citep{pearceBilinearMLPsEnable2025} make an MLP's weight tensor analyzable by eigendecomposition, though by changing the architecture rather than analyzing trained networks as they are. That weight structure carries interpretable organization is supported by evidence of modularity in trained and pruned networks \citep{filanClusterabilityNeuralNetworks2021, frankleLotteryTicketHypothesis2019}. The closest relative of our construction is relevance propagation: layer-wise relevance propagation~\citep{bachPixelWiseExplanationsNonLinear2015} redistributes a prediction backward using exactly the weight--activation products $W_{ij}a_j$ that form our arbor entries, with variants derived from local Taylor expansions \citep{montavonExplainingNonLinearClassification2017}, separating contributions by sign \citep{shrikumarLearningImportantFeatures2019} as our sign split does, and conditioning on latent channels \citep{achtibatAttributionMapsHumanUnderstandable2023}. The last of these, concept relevance propagation (CRP), is the closest relative of BFT: it too makes the backward pass concept-conditional and reads a cross-layer concept graph from the result, but it conditions on the network's own predefined channels, masking relevance to flow through one channel at a time, whereas BFT conditions on distributed factors it discovers by jointly factorizing a whole stimulus population's arbors. The difference is what the decomposition ranges over. These methods decompose \emph{one prediction at a time}, yielding a relevance vector for a single sample; we factorize the arbors of an entire stimulus population jointly, so the recovered factors describe structure shared across stimuli. The trace therefore branches into a tree of circuits rather than following a single path.

\paragraph{Concepts across layers and argumentative explanations.}
Concept-based explanations decompose activations into concepts and relate concepts of different layers. CRAFT \citep{fel2023craft} factorizes a layer's activations with NMF, recursively factorizes an earlier layer on the image crops of a concept that is too broad, and scores concept importance with Sobol indices. The Visual Concept Connectome (VCC; \citealp{kowal2024visual}) discovers concepts at several layers from segmented image regions and estimates the connection between concepts of adjacent layers with an attribution test on concept activation vectors. Both factorize activations. BFT factorizes the weight--activation products, which by Proposition~\ref{prop:scaled} weights each input unit by how strongly the next layer reads it and gives every connection between two layers a score in its connection factor; these scores are what our pruning tests rank. Like CRAFT, BFT links a parent factor to its child through the stimuli that drive the parent, but it weights stimuli by their selectivity for the parent relative to the other factors of its layer and traces every layer automatically rather than refining single concepts on demand. Argumentative explanations read a network as a bipolar argumentation framework in which each input to a neuron supports or attacks it: DAX \citep{albini2020dax} derives such frameworks for single predictions, and Argflow \citep{dejl2021argflow} is a toolkit for building and visualizing them. Our sign split of the arbor into $J^+$ and $J^-$ corresponds to this support/attack distinction, computed jointly over a population of stimuli rather than for a single input.

\paragraph{Matrix factorization and baselines.}
NMF was introduced as a parts-based decomposition with an inherently interpretable non-negative basis \citep{leeLearningPartsObjects1999, hoyer2004non} and has been applied to network internals before, to obtain neuron groups more meaningful than single channels \citep{olahBuildingBlocksInterpretability2018} and to localize semantic concepts in CNN feature maps \citep{collinsDeepFeatureFactorization2018, carterActivationAtlas2019}. Rank and initialization are often fixed by hand in this literature, without checking whether the recovered factors are reproducible; we fix initialization deterministically \citep{boutsidis2008svd} and select rank by stability and reconstruction criteria \citep{brunetMetagenesMolecularPattern2004}.


\section{Method Details}
\label{appx:method}

This section provides details for the method outlined in §§\ref{sec:setup}--\ref{sec:fingerprint-def}: the exact construction of the arbor matrix, the rank-selection rule, the backward pass, and the projection of new stimuli. Throughout, $S$ is the number of stimuli, $W^l \in \mathbb{R}^{n_l \times n_{l-1}}$ the weight matrix of layer $l$, and $\boldsymbol{\pi} \in \mathbb{R}^S_{\geq 0}$ the per-stimulus weights passed down from the parent node (i.e., from layer $l+1$); we write $\boldsymbol{\pi}$ without the layer superscript used in §\ref{sec:backward}, here and in Algorithm~\ref{alg:bft}.

\subsection{Arbor Construction}
\label{appx:arbor}

\textbf{Input reduction $\phi$.} Every layer is reduced to a weight matrix and a per-stimulus input vector $\phi_{l-1}(\mathbf{a}^{l-1}_s) \in \mathbb{R}^{n_{l-1}}$ of matching length, after which all downstream steps are identical. For a fully connected layer, $\phi$ is the identity. For a convolutional layer the weight is flattened from $(C_\mathrm{out}, C_\mathrm{in}, k_H, k_W)$ to $(C_\mathrm{out},\, C_\mathrm{in}k_Hk_W)$ and $\phi$ extracts and pools local patches (Appendix~\ref{appx:conv-arbor}). For an attention layer the weight is the value projection $W_V$ and $\phi$ is the attention-weighted token mixture (Appendix~\ref{appx:attn-arbor}). This shared interface is what lets the trace run through MLPs, CNNs and Transformer blocks without architecture-specific code.

\textbf{Normalization.} Writing $\mathbf{v}_s = \phi_{l-1}(\mathbf{a}^{l-1}_s)$, the input is $\ell_2$-normalized,
\begin{equation}
  \hat{\mathbf{v}}_s = \mathbf{v}_s / (\|\mathbf{v}_s\|_2 + \varepsilon),
\end{equation}
which decouples \emph{direction} (which inputs are engaged) from \emph{magnitude} (how strongly), so that the factorization recovers co-activation patterns rather than overall activation scale ($\varepsilon$ is a small constant throughout for numerical stability). Normalization is applied only when $\boldsymbol{\pi}$ is non-uniform, i.e.\ at inner layers. At the root, where $\boldsymbol{\pi} = \mathbf{1}$, it is skipped, so the root arbor is exactly the layer's own weight--activation product and its reconstruction is directly comparable to the bias-free pre-activation (Appendix~\ref{appx:eval}).

\textbf{Per-neuron arbors and stimulus weights.} The arbor $J^{(i)}_s \in \mathbb{R}^{n_{l-1}}$ of output unit $i$ on stimulus $s$ is the elementwise product of that unit's weight row with the normalized input,
\begin{equation}
  J^{(i)}_s[j] = \boldsymbol{\pi}[s]\,W^l[i,j]\,\hat{\mathbf{v}}_s[j],
  \quad j = 1, \dots, n_{l-1},
\end{equation}
whose entries are exactly the additive terms of unit $i$'s pre-activation $z_{s,i} = \sum_j W^l_{i,j}\,a_{s,j}^{l-1}$. The arbor therefore records not only \emph{that} unit $i$ responds, but \emph{through which upstream weights}. At the root, where $\boldsymbol{\pi} = 1$ and normalization is skipped, this reduces to $J^{(i)}_s[j] = W^l[i,j] a_{s,j}^{l-1}$, the arbor as defined in the main text (Eq.~\ref{eq:arbor}). Stimuli in the lowest-$\tau$ quantile of $\boldsymbol{\pi}$ have their rows zeroed before factorization, so that samples irrelevant to the circuit currently being traced do not dilute the factor structure; $\tau = 0$ disables the gate. Because $\boldsymbol{\pi}$ is uniform at the root, the gate is inactive there regardless of $\tau$.

\textbf{Concatenation.} The arbors of all $n_l$ output units are concatenated horizontally to form the rows of the \emph{arbor matrix}
\begin{equation}
  J_l \in \mathbb{R}^{S \times (n_l n_{l-1})}, \quad
  J_l[s,\, (i-1)n_{l-1}+j] = J^{(i)}_s[j],
\end{equation}
so that a single factorization can discover patterns spanning several output units at once: a factor may claim part of the arbor of many units, which is what a distributed circuit looks like. This also fixes the cost of the method---one dense $S \times (n_l n_{l-1})$ matrix per node---which is what motivates the spatial pooling of Appendix~\ref{appx:conv-arbor} and the restriction to high-confidence stimuli (Appendix~\ref{appx:populations}).

\textbf{Sign split.} $J^+ = [J]_+$ collects the excitatory contributions to each pre-activation and $J^- = [-J]_+$ the inhibitory ones. Where the layer input is non-negative---sigmoid or ReLU units, and non-negative pixel encodings, which covers the MLPs and all post-ReLU convolutional inputs used here---the split coincides with the sign of the weight, so $J^-$ isolates exactly the suppressive part of the arbor. Where the input is signed (normalized CIFAR-10 and ImageNet pixels entering the stem convolution, post-LayerNorm activations in the Transformer block, and the post-GELU input of its second FFN layer) the split is still by contribution sign, but a single weight may contribute to both parts across stimuli. Only $J^+$ is propagated backward. An inhibitory factor fires more strongly when its preferred input is \emph{absent}, so the selectivity rule of Appendix~\ref{appx:backward} (which up-weights the stimuli that most drive a factor) would up-weight stimuli lacking the input, tracing absence instead of presence. Inhibitory factors are therefore reported per layer as complementary diagnostics of what a circuit suppresses, but they do not steer the trace. They are nonetheless fitted at every node, subtracted in the signed reconstruction (Appendix~\ref{appx:eval}), and included in the pruning scores, which sum the excitatory and inhibitory connection factors.

\subsection{Arbor NMF and Weight-Scaled Activations}
\label{appx:prop}

This subsection makes precise how the weights enter the factorization. Fix one node and write $A \in \mathbb{R}^{S \times n}$ for its per-stimulus inputs $\phi_{l-1}(\mathbf{a}^{l-1}_s)$, after the stimulus weighting, normalization and gating of Appendix~\ref{appx:arbor} (all three rescale or zero rows of $A$), and $P = [W^l]_+ \in \mathbb{R}^{n_l \times n}$ for the positive part of the layer's weights. If $A \ge 0$, the positive arbor is $J^+[s,(i,j)] = P_{ij} A_{sj}$: column $(i,j)$ of $J^+$ is the input column $A_{:,j}$ times the scalar $P_{ij}$. Let $c_j = \|P_{:,j}\|_2$ be the norm of input unit $j$'s outgoing positive weights and $\tilde{A} = A\,\mathrm{diag}(c)$ the inputs scaled by it.

\begin{proposition}
\label{prop:scaled}
Let $A \ge 0$ and $K \ge 1$. For every $W_\mathrm{stim} \in \mathbb{R}^{S \times K}_{\ge 0}$,
\begin{equation*}
\min_{H \ge 0} \|J^+ - W_\mathrm{stim} H^\top\|_F^2 \;=\; \min_{U \ge 0} \|\tilde{A} - W_\mathrm{stim} U^\top\|_F^2,
\end{equation*}
with $H \in \mathbb{R}^{n_l n \times K}$ and $U \in \mathbb{R}^{n \times K}$, and if $U$ attains the right-hand minimum, then $H[(i,j),k] = P_{ij} U_{jk} / c_j$ (and $0$ where $c_j = 0$) attains the left-hand one. Hence the rank-$K$ NMF of $J^+$ and the rank-$K$ NMF of $\tilde{A}$ have the same optimal value and the same optimal stimulus factors $W_\mathrm{stim}$, and the corresponding $H$ and $U$ (with $U_{jk} = 0$ where $c_j = 0$, which is optimal) have equal column norms, so every component has the same informativity $\lambda_k$.
\end{proposition}

\noindent\textit{Proof.} For fixed $W_\mathrm{stim}$ both objectives separate over columns. Let $r(\mathbf{x}) = \min_{\mathbf{h} \ge 0} \|\mathbf{x} - W_\mathrm{stim}\mathbf{h}\|_2^2$ for $\mathbf{x} \in \mathbb{R}^S$. Multiplying $\mathbf{h}$ by $t > 0$ maps the feasible set onto itself, so $r(t\mathbf{x}) = t^2 r(\mathbf{x})$, and $t\mathbf{h}^*$ is optimal for $t\mathbf{x}$ whenever $\mathbf{h}^*$ is optimal for $\mathbf{x}$ (for $t = 0$ both sides vanish). Therefore
\begin{align*}
\min_{H \ge 0} \|J^+ - W_\mathrm{stim} H^\top\|_F^2 &= \textstyle\sum_j \sum_i P_{ij}^2\, r(A_{:,j}) \\ &= \sum_j c_j^2\, r(A_{:,j}) \\
&= \textstyle\sum_j r(c_j A_{:,j}) \\ &= \min_{U \ge 0} \|\tilde{A} - W_\mathrm{stim} U^\top\|_F^2 .
\end{align*}
If row $\mathbf{u}_j$ of $U$ is optimal for $c_j A_{:,j}$, then $\mathbf{u}_j / c_j$ is optimal for $A_{:,j}$ and $P_{ij}\mathbf{u}_j / c_j$ for $P_{ij} A_{:,j}$, which is the stated $H$. Both problems thus have the same objective as a function of $W_\mathrm{stim}$, and so the same minimizers. Finally, for $c_j > 0$, $\sum_i H[(i,j),k]^2 = U_{jk}^2 \sum_i P_{ij}^2 / c_j^2 = U_{jk}^2$, and for $c_j = 0$ both sides vanish, so $\|H_{:,k}\|_2 = \|U_{:,k}\|_2$, and $\lambda_k$, the product of the two factor norms, agrees. $\square$

The statement is about the optimization problem, not the solver: mini-batch NMF run on $J^+$ and on $\tilde{A}$ need not stop at the same point, and BFT factorizes $J^+$ itself. Convolutional and attention layers have the same form, with $A$ the pooled patches or the attention-weighted token mixture and $P$ the flattened kernel or $[W_V]_+$. Where the input is signed (the stem convolutions on normalized pixels, the post-LayerNorm input of the attention layer), each column of $J^+$ is either $[W^l_{ij}]_+ [A_{:,j}]_+$ or $[-W^l_{ij}]_+ [-A_{:,j}]_+$, depending on the sign of the weight, and the same argument gives $\tilde{A} = \bigl[[A]_+ \mathrm{diag}(c^+),\ [-A]_+ \mathrm{diag}(c^-)\bigr]$ with $c^\pm_j$ the column norms of $[\pm W^l]_+$. The equivalence rests on every arbor column being a fixed multiple of one input column; a construction that scaled each term by a per-stimulus property of the target unit, such as its activation, would break it. What the weights add over factorizing the activations is therefore twofold: the scaling $c_j$, which weights each input unit by how strongly the layer reads it, so that inputs the layer ignores do not shape the factors; and the connection factor, which distributes each input factor over the individual weights in proportion to $P_{ij}$ and which the pruning tests rank. The weight-term control (Appendix~\ref{appx:validation}) compares against the factorization of the activations without this scaling.

\subsection{Rank Selection: AutoNMF}
\label{appx:rank}

A single fit is performed at the upper bound $k_\mathrm{max}$ and then pruned, which avoids refitting at every candidate rank; $k_\mathrm{max}$ is floored at $2$. Two criteria are combined, both operating on the components sorted by decreasing $\lambda$ (§\ref{sec:nmf}). The \emph{spectral} criterion scans the consecutive ratios from the top: if the first ratio satisfying $\lambda_j / \lambda_{j+1} \geq 1.5$ occurs at position $j$, it sets $k_\mathrm{ratio} = j - 1$, floored at $1$ (the count stops one component short of the first detected gap; a gap directly after the leading component keeps that component); if no ratio reaches the threshold it returns $k_\mathrm{max} - 1$. The \emph{reconstruction} criterion takes $k_\mathrm{recon}$ as the smallest rank whose truncated reconstruction satisfies $\|J^+ - J^+_K\|_F / \|J^+\|_F \leq \varepsilon_r$ (we use $\varepsilon_r = 0.4$), and $k_\mathrm{max}$ if the bound is never met. The effective rank is
\begin{equation}
  K^* = \min\bigl(\max(k_\mathrm{ratio},\, k_\mathrm{recon}),\, k_\mathrm{max}\bigr),
\end{equation}
floored at $1$. The spectral term prevents splitting one circuit into near-degenerate copies; the reconstruction term prevents discarding structure the layer actually uses. The ratio threshold 1.5 and reconstruction tolerance $\varepsilon_r$ are held fixed across all experiments; $k_\mathrm{max}$ is set per layer of each architecture by the held-out sweep of Appendix~\ref{appx:rank-sweep}. Because the truncation error is computed from the single $k_\mathrm{max}$ fit rather than from independent fits at each rank, selection costs one factorization per node. The positive and negative parts run this procedure independently, so a layer may carry more excitatory than inhibitory circuits.

\subsection{Backward Propagation}
\label{appx:backward}

In the implementation both factors of §\ref{sec:nmf} are stored rescaled by $\sqrt{\lambda_k}$, splitting a component's magnitude evenly between its two sides so that the stored pair reconstructs $J_l$ directly; every loading used downstream, in the stimulus weights of §\ref{sec:backward} and in the fingerprint of §\ref{sec:fingerprint-def}, is this $\sqrt{\lambda}$-scaled loading. The routing multiplies these stored loadings by $\lambda_k$, so the unit-norm loading is weighted by $\lambda_k^{3/2}$ in total, and informativity enters the routing superlinearly.

The stimulus relative contributions of §\ref{sec:backward} are what make the trace a connected path rather than a sequence of independent per-layer decompositions. Because the denominator sums over all factors at the layer, stimuli that drive \emph{every} circuit are suppressed, and the layer below is factorized on the subpopulation that preferentially routes through the selected factor $k^*$. The per-layer branching factor $B_l$ caps how many factors are being traced backward; a full branching tree, growing exponentially with depth, is computationally infeasible. Branching is capped at the selected rank, $\min(B_l, K^*)$, so a layer that factorizes into fewer circuits than requested simply spawns fewer children. A node depends only on the stimulus weights along its own path, so raising $B_l$ adds branches without changing the existing ones.

\subsection{Projecting New Stimuli}
\label{appx:nnls}

The connection factors at an inner node were fitted on a \emph{stimulus-weighted} arbor, so projecting a new stimulus with an unweighted arbor would place it in a different space and degrade the fit at every node below the root. The projection therefore mirrors the backward pass rather than solving each node independently. At the root, the unweighted arbor $\hat{J}_L[s',:]$ is formed with $\boldsymbol{\pi}[s'] = 1$ (matching the trace) and a non-negative least-squares problem is solved per stimulus against the stored basis,
\begin{equation}
  \hat{w}^L_{s'} = \arg\min_{x \geq 0}
  \bigl\| H^L_\mathrm{conn}\, x - \hat{J}_L[s',:] \bigr\|_2^2 .
\end{equation}
Child stimulus weights are then computed from $\hat{w}^L_{s'}$ and the stored $\boldsymbol{\lambda}^L$ by exactly the selectivity rule of §\ref{sec:backward}, the correspondingly weighted arbor is built at layer $L-1$ (with each node's $\tau$ gate, its quantile taken over the projected stimuli's own weights), and the procedure recurses. Every node's NNLS thus operates in the same weighted space as the factors stored there. The projected loadings $\hat{w}^l_{s'}$ across all nodes form the stimulus's fingerprint, exactly as in §\ref{sec:fingerprint-def}. Inhibitory loadings can be projected the same way against $J^-$, but are not used for fingerprinting. The fixed tree structure, connection factors and $\lambda$ spectra are never modified, so a projected stimulus yields a fingerprint directly comparable to those of the population the tree was fitted on; re-projecting that population is the round-trip check reported in Appendix~\ref{appx:validation}.

\subsection{Convolutional Arbor Approximation}
\label{appx:conv-arbor}

For a convolutional layer with weight $W \in \mathbb{R}^{C_\mathrm{out} \times C_\mathrm{in} \times k_H \times k_W}$ and input feature maps of size $H\!\times\!W$, the full per-location joint arbor would have $C_\mathrm{out} \cdot C_\mathrm{in} \cdot k_H \cdot k_W \cdot H \cdot W$ columns, which is intractable. We unfold, with padding $\lfloor k_H/2 \rfloor \times \lfloor k_W/2 \rfloor$, to extract all $k_H \!\times\! k_W$ patches at every spatial position, yielding an $(S,\, C_\mathrm{in} k_H k_W,\, HW)$ tensor, then reduce over the $HW$ positions to a single $(S,\, C_\mathrm{in} k_H k_W)$ vector per sample. Average pooling is used throughout. The resulting arbor width is $C_\mathrm{out} \cdot C_\mathrm{in} \cdot k_H \cdot k_W$: at most $256 \cdot 128 \cdot 9 = 294{,}912$ for the SmallCNN (CIFAR-10) and $1000 \cdot 512 \cdot 1 = 512{,}000$ for the SqueezeNet classifier convolution. The approximation discards absolute spatial position within the feature map---two filters responding to the same feature at different locations become indistinguishable---but preserves co-activation patterns across the filter bank, and it is the reason causal reconstruction is not run for convolutional layers (Appendix~\ref{appx:eval}): the pooling is not invertible.

\subsection{Attention Arbor}
\label{appx:attn-arbor}

Attention mixes tokens with data-dependent weights, so there is no single fixed matrix whose rows can be read as arbors. We collapse the token axis first. Given post-LayerNorm token activations $\mathbf{x}_{s,t} \in \mathbb{R}^{d_\mathrm{model}}$ and the softmax attention scores $\alpha_{s,t}$ from the read-out (CLS) token to every token---averaged over heads---the \emph{effective input} is the convex combination $\mathbf{x}^\mathrm{eff}_s = \sum_t \alpha_{s,t}\,\mathbf{x}_{s,t}$. Since the scores are non-negative and sum to one, this collapses the token axis without introducing a second weight matrix. The joint arbor is then formed exactly as for a fully connected layer using the value projection $W_V$ as the weight matrix. This attributes the attention sublayer's contribution to the read-out token across $(W_V, \mathbf{x}^\mathrm{eff})$ pairs while treating the attention pattern itself as a given routing. Query and key projections are not factorized; the NNLS projection of Appendix~\ref{appx:nnls} is likewise not evaluated through attention nodes, since the effective input for a new stimulus depends on its own attention pattern.

\subsection{Evaluation Protocol}
\label{appx:eval}

A factorization can fit a matrix well without describing the computation that produced it, so BFT is evaluated along two independent axes plus a control on its central design choice. Appendix~\ref{appx:validation} gives the operational details of each measurement.

\textbf{Faithfulness.} \emph{Causal reconstruction} asks whether the factors can stand in for the layer. Inverting the normalization, stimulus weighting and thresholding of Appendix~\ref{appx:arbor}, the signed reconstruction $W_\mathrm{stim} \Lambda H_\mathrm{conn}^\top - W^-_\mathrm{stim}\Lambda^- H^{-\top}_\mathrm{conn}$ is summed over the input axis to give an estimated pre-activation $\hat{z}$; $\hat{z}$ plus the layer bias $\mathbf{b}^l$ is injected in place of the layer's real output while the rest of the network runs unchanged. We report the \emph{causal reconstruction} $R^2 = 1 - \| z - \hat{z}\|_2^2/\| z - \bar{z}\|_2^2$ against the bias-free pre-activation $z = W^l \mathbf{a}^{l-1}$, pooled over stimuli and units. Because it needs a recoverable pre-activation and re-running the network from the injected layer, this measure is defined only for fully connected layers whose input is a plain activation vector; it is run and reported on the two MLPs (convolutional inputs are pooled, Appendix~\ref{appx:conv-arbor}, and the fully connected layers of the TinyViT read one token of a sequence). \emph{Round-trip fidelity} of the NNLS projection (Appendix~\ref{appx:nnls}) and \emph{initialization stability} of the factors complete this axis.

\textbf{Class-relevant structure.} We ask whether the fingerprint of §\ref{sec:fingerprint-def} is a better description of a stimulus than the layer activations, using silhouette score and $k$-NN accuracy against the raw activations, at both native and matched dimension baselines. Where the task label is coarse we also evaluate against a finer label the network was never trained on, which tests whether the fingerprint encodes within-class computational structure that the activation geometry does not surface.

\textbf{Weight-term control.} The defining choice of BFT is factorizing the weight--activation products $W_{ij}^l\,a_{s,j}^{l-1}$ rather than $\mathbf{a}$ alone. We probe it by fitting, for every node of the fingerprint slice, an NMF of the same rank on that node's activations alone (Appendix~\ref{appx:validation}) and comparing the class separability of the resulting concatenated loadings. The activation-only variant has no weight structure to trace between layers, so it takes each node's stimulus weights from the arbor tree.

\section{Experimental Details}
\label{appx:experiments}

All five settings share one implementation; they differ only in the model, the stimulus population, and the per-layer rank/branch vectors of their tree, listed in Table~\ref{tab:bft-hyperparams}.

\subsection{Computing Infrastructure}
\label{appx:compute}

All experiments run on a single machine under Ubuntu 22.04 with Python 3.13. The two MLPs are trained and traced on CPU; the SmallCNN (CIFAR-10), the TinyViT and the pretrained SqueezeNet use a single consumer GPU (an NVIDIA RTX 2080 or better is sufficient, as none of the models exceeds a few million parameters). Peak resident memory stays under $100$\,GB, dominated by the dense $S \times (n_l n_{l-1})$ arbor matrix (Appendix~\ref{appx:arbor}), which the restriction to high-confidence stimuli (Appendix~\ref{appx:populations}) bounds on CIFAR-10. A single BFT trace plus its figure export takes minutes on the MLPs and the ViT, about an hour for the CIFAR-10 CNN at $S = 2{,}000$, and about $3$ hours for the SqueezeNet spine; including the held-out rank sweep of Appendix~\ref{appx:rank-sweep}, the two convolutional settings cost roughly $3$ and $9$ GPU-hours, and the full pipeline---training the from-scratch models, tracing the tree, and executing the validation suite of Appendix~\ref{appx:validation} once per setting---completes in under $20$ GPU-hours in total. The software stack is PyTorch $2.14$, torchvision $0.29$, scikit-learn $1.9$, NumPy $2.5$, SciPy $1.18$ and Matplotlib $3.11$ (pinned in the code release); NMF uses scikit-learn's \texttt{MiniBatchNMF} (Appendix~\ref{appx:nmf-settings}).

\subsection{Models, Data and Training}
\label{appx:models}

\textbf{TinyViT (MNIST even/odd).} $28\!\times\!28$ images are split into $16$ non-overlapping $7\!\times\!7$ patches, linearly embedded to dimension $32$, prepended with a learnable CLS token and added positional embeddings, and processed by a \emph{single} Transformer block (LayerNorm $\to$ 2-head MHA $\to$ LayerNorm $\to$ FFN $32\!\to\!64\!\to\!32$ with GELU, both sublayers residual), then LayerNorm and a linear head to 2 classes with log-softmax output. The task is even/odd over all ten digits. Trained with Adam ($10^{-3}$), cosine annealing ($T_\mathrm{max}=30$), NLL loss, batch size 64, for 30 epochs; 5 seeds are trained, seed 0 is analyzed. BFT traces the four weight matrices of the block listed here in forward order: the value projection $W_V$ (an \texttt{attn} layer, Appendix~\ref{appx:attn-arbor}), the output projection $W_O$, and the two FFN matrices. For the three non-attention layers the CLS-token activation at the corresponding boundary is used as the per-stimulus input, which has the same $(S, d)$ shape as an MLP layer input.

\textbf{SimpleMLP (MNIST).} \texttt{Flatten} $\to$ blocks of $[\texttt{Linear}, \texttt{Sigmoid}]$ $\to$ $\texttt{Linear} \to \texttt{Softmax}$, in two configurations: $784 \!\to\! 8 \!\to\! 4 \!\to\! 2$ for even/odd on the digit subset $\{0,1,3,4\}$ (${\sim}24{,}600$ training images), and $784 \!\to\! 40 \!\to\! 20 \!\to\! 10$ for 10-way digit classification on the full $60{,}000$-image training set. Images are used as raw $[0,1]$ tensors with no input normalization. The $8\!\times\!4\!\times\!2$ model is trained with Adam ($10^{-3}$), batch size 32, for 30 epochs with cross-entropy; the $40\!\times\!20\!\times\!10$ model with Adam ($3\!\times\!10^{-3}$) and cosine annealing ($T_\mathrm{max}=30$), batch size 64, for 30 epochs. Five seeds ($0$--$4$) are trained for each.

\textbf{SmallCNN (CIFAR-10).} Four blocks of $[\texttt{Conv}3\!\times\!3\ (\text{no bias}), \texttt{BatchNorm}, \texttt{ReLU}, \texttt{MaxPool}2]$ with channels $3\!\to\!32\!\to\!64\!\to\!128\!\to\!256$, followed by global average pooling and a single \texttt{Linear}$(256, 10)$ classifier---five weight layers in total, all of which BFT traces. Trained with SGD (lr $0.1$, momentum $0.9$, weight decay $5\!\times\!10^{-4}$), cosine annealing over 150 epochs, batch size 128; augmentation is random crop ($32$, padding $4$) and random horizontal flip, with per-channel normalization to mean $(0.4914, 0.4822, 0.4465)$ and std $(0.2470, 0.2435, 0.2616)$. Five seeds ($0$--$4$) are trained; the seed-0 model produces the figures.

\textbf{SqueezeNet 1.1 (ImageNet).} The pretrained torchvision checkpoint (\texttt{IMAGENET1K\_V1}, 1.24\,M parameters, $58.2\%$ top-1) is used without fine-tuning. SqueezeNet's Fire modules contain parallel expand branches, which violate BFT's sequential-chain assumption, so we trace only the \emph{squeeze spine}: the stem convolution \texttt{features.0}, the eight $1\!\times\!1$ squeeze convolutions inside the Fire modules, and the $1\!\times\!1$ classifier convolution \texttt{classifier.1}---ten layers. Evaluation uses the standard \texttt{Resize}(256) / \texttt{CenterCrop}(224) / normalization pipeline on the ImageNet validation split. The 1000-way output is grouped into eight super-categories (airplane, ship, car, bicycle, elephant, bear, dog, bird), modeled on those of \citet{geirhos2018generalisation}, each traced on two ImageNet classes.

\subsection{Stimulus Populations}
\label{appx:populations}

Activations are collected from correctly classified evaluation samples. For the fully connected and attention models the full correctly classified test split is used: $S = 4{,}080$ for the $8\!\times\!4\!\times\!2$ even/odd MLP, $9{,}652$ for the $40\!\times\!20\!\times\!10$ digit MLP, and $9{,}820$ for the TinyViT. For the CIFAR-10 CNN a restriction to high-confidence stimuli retains the top-$m$ most confident correct samples per class, ranked by the largest logit, which bounds the size of the joint arbor: $m = 200$ per CIFAR-10 class ($S = 2{,}000$). On ImageNet the cap of $m = 250$ per super-category is never reached: a category has $100$ validation images, and all $544$ correctly classified ones ($53$--$80$ per category) are traced. The tree and every analysis, including the validation suite of Appendix~\ref{appx:validation}, run on the same traced population. Out-of-distribution and held-out stimuli are never refitted; they are projected onto the fixed factors of the fingerprint slice by the backward-weighted NNLS of Appendix~\ref{appx:nnls}.

\subsection{BFT Hyperparameters}
\label{appx:hyperparams}

Table~\ref{tab:bft-hyperparams} gives, for each setting, the per-layer rank bounds $k_\mathrm{max}$ and branch vector $B$ of the tree, the stimulus-weight quantile $\tau$, the population size $S$, and the effective ranks $K^*$ realized, in forward layer order (input-side first). All settings use selectivity weighting (§\ref{sec:backward}), no transform of the arbor matrix before the sign split, and---for the convolutional settings---average spatial pooling; $\tau$, the weighting and the pooling method are inherited design choices, not tuned.

\begin{table*}[h]
\centering
\small
\caption{Per-experiment BFT settings, in forward layer order (input-side first). Each setting fits one tree on its stimulus population: rank bounds $k_\mathrm{max}$ and branch vector $B$ are assembled by the held-out selection of Appendix~\ref{appx:rank-sweep}; $\tau$ is the stimulus-weight quantile zeroed before factorization, $S$ the number of traced stimuli, and $K^*$ the effective ranks the criterion of Appendix~\ref{appx:rank} selects (a range where nodes at a layer differ). ``dim'' is the fingerprint dimension $\sum_i K_i$ of the tree's top-2 slice (§\ref{sec:fingerprint-def}). Tasks are, in order: MNIST even/odd on digits $\{0,1,3,4\}$; 10-way MNIST; CIFAR-10; MNIST even/odd; ImageNet-8.}
\label{tab:bft-hyperparams}
\begin{tabular}{@{}lcccc@{}}
\toprule
\textbf{Setting} & $k_\mathrm{max}$ & $B$ & $\tau$ & dim \\
\midrule
MLP $8\!\times\!4\!\times\!2$    & $[7,6,4]$        & $[1,2,4]$      & $0.5$ & $5$ \\
MLP $40\!\times\!20$  & $[10,11,14]$     & $[1,2,14]$     & $0.7$ & $46$ \\
SmallCNN              & $[6,7,7,10,14]$  & $[1,1,1,3,14]$ & $0.0$ & $143$ \\
TinyViT               & $[7,10,7,10]$    & $[1,1,2,10]$   & $0.0$ & $80$ \\
SqueezeNet            & {\scriptsize $[6,5,7,6,7,6,6,4,6,16]$} & $[1^{\times 8},2,16]$ & $0.0$ & $104$ \\
\midrule
\textbf{Setting} & $S$ & \multicolumn{3}{c}{$K^*$ per layer} \\
\midrule
MLP $8\!\times\!4\!\times\!2$    & $4{,}080$ & \multicolumn{3}{c}{7,\,1--2,\,2} \\
MLP $40\!\times\!20$  & $9{,}652$ & \multicolumn{3}{c}{10,\,2--7,\,8} \\
SmallCNN              & $2{,}000$ & \multicolumn{3}{c}{5,\,3,\,1--4,\,10,\,13} \\
TinyViT               & $9{,}820$ & \multicolumn{3}{c}{6--7,\,10,\,7,\,10} \\
SqueezeNet            & $544$     & \multicolumn{3}{c}{\scriptsize 4--5,\,2--4,\,1--4,\,1--3,\,1--6,\,1--5,\,2--6,\,4,\,3--6,\,16} \\
\bottomrule
\end{tabular}
\end{table*}

Each experiment fits one tree on its population; every circuit, purity, validation and pruning result reads the full tree, every fingerprint, separability and OOD result its top-2 slice (§\ref{sec:fingerprint-def}). Branching is capped at the selected rank, $\min(B_l, K^*)$, so a layer that factorizes into fewer circuits than its branch entry allows simply spawns fewer children: the digit MLP's output arbor selects $K^* = 8$ and yields eight class circuits rather than the fourteen its branch entry permits, and the CIFAR-10 output selects $K^* = 13$ of $14$.

\subsection{Selecting the Rank Bounds}
\label{appx:rank-sweep}

The tree's per-layer bounds $k_\mathrm{max}$ are selected by an explicit criterion that never sees a fingerprint or separability metric, so selecting on it cannot inflate the separability results the paper reports. For every traced layer we sweep the rank $K = 1, \dots, k_\mathrm{cap}$ (on the grid $1,2,3,4,6,8,\dots,16$ for the two arbors with more than $100{,}000$ columns, CIFAR-10 conv4 and the SqueezeNet classifier) on that layer's positive arbor (pooling the curves of up to two nodes per layer): each NMF is fit on a $70\%$ stimulus split of at most $900$ rows, stratified by class (the only place labels enter the selection, to keep the class proportions of the two splits equal), and scored by reconstruction $R^2$ on the held-out $30\%$, and $\hat{K}_l$ is the smallest rank whose held-out $R^2$ is within $0.01$ of that layer's best. Held-out and in-sample $R^2$ track each other closely at every layer of every model---the arbor NMF does not overfit at these ranks---so the criterion in effect picks the start of the reconstruction plateau, and the held-out split is what demonstrates the plateau is not an overfit. The sweep ceilings are $k_\mathrm{cap} = 8$ for the even/odd MLP, $10$ for the TinyViT and $16$ otherwise; layers whose held-out curve had not plateaued by the ceiling (the SqueezeNet classifier and two ViT layers) take $\hat{K}_l = k_\mathrm{cap}$, a bound rather than an interior selection.

Three structural constraints then turn the per-layer $\hat{K}_l$ into the tree profile of Table~\ref{tab:bft-hyperparams}: the output rank is floored at $n_\mathrm{classes} + 4$ ($+2$ for the two binary models), so every class can in principle receive its own circuit; every output factor is traced ($B_L = k^L_\mathrm{max}$); and every circuit branches at least once one layer back ($B_{L-1} \geq 2$; $3$ on CIFAR-10). All remaining branch entries are $1$. As a consistency check, the selection is re-derived on the final tree's own arbors. Only the rank is swept; $\tau$, the selectivity weighting and the pooling method are inherited design choices, not tuned.

The fingerprint is not a separate fit: it is the tree's top-2 slice (§\ref{sec:fingerprint-def}), so no hyperparameter is selected for it. Truncating rather than concatenating the whole tree reflects a consistent empirical pattern: the class-separable part of the fingerprint lives in the output-side loadings, and stacking the many deep, weakly class-specific nodes dilutes it, while the circuit analyses themselves need the deep trace.

\subsection{Factorization Settings}
\label{appx:nmf-settings}

Table~\ref{tab:nmf-settings} lists the solver configuration. Fitting is done in \texttt{float32} on the positive and negative arbors independently, so the two parts may select different effective ranks. The mini-batch size adapts to the population, $\max(64, \min(1024, \lfloor S/4 \rfloor))$, which keeps four batches per epoch up to $S = 4{,}096$ and nine to ten on the digit MLP and the TinyViT. Initialization is \texttt{nndsvda} \citep{boutsidis2008svd} except when the requested rank exceeds $\min(S,\, n_l n_{l-1})$, where it falls back to \texttt{random}. The reconstruction floor $\varepsilon_r$ of Appendix~\ref{appx:rank} is left at its default of $0.4$ in all reported runs. It acts as a lower bound on the rank rather than an accuracy guarantee: the selected $K^*$ is usually set by the spectral criterion or by $k_\mathrm{max}$, so the realized reconstruction is typically much better than $\varepsilon_r$. Combined with the spectral criterion this yields the $K^*$ values in Table~\ref{tab:bft-hyperparams}. The stability check of Appendix~\ref{appx:validation} forces \texttt{random} initialization at every seed, so that it measures genuine initialization sensitivity.

\begin{table}[h]
\centering
\caption{NMF solver settings.}
\label{tab:nmf-settings}
\begin{tabular}{@{}ll@{}}
\toprule
\textbf{Setting} & \textbf{Value} \\
\midrule
Implementation & scikit-learn \texttt{MiniBatchNMF} \\
Loss / update & Frobenius, online multiplicative \\
Initialization & \texttt{nndsvda} (fallback \texttt{random}) \\
Max iterations & $500$ \\
Tolerance / patience & $10^{-3}$ / $5$ \\
Regularization & none ($\ell_1$ ratio $0$) \\
Precision & \texttt{float32} \\
Spectral gap threshold & $\lambda_k/\lambda_{k+1} \geq 1.5$ \\
Reconstruction floor $\varepsilon_r$ & $0.4$ \\
\bottomrule
\end{tabular}
\end{table}

\subsection{Validation Suite}
\label{appx:validation}

All quantitative results come from a single suite run once per setting, on the full traced population ($500$ NMF iterations inside BFT and $300$ for auxiliary refits, $5$ stability seeds, an $800$-row stimulus subsample for the repeated NMF fits). Faithfulness, stability and rank robustness are measured on the full tree; separability and the weight-term control on its top-2 fingerprint slice (§\ref{sec:fingerprint-def}).

\textbf{Stability.} For each traced layer, the arbor $J^+$ of one node (the layer's first in breadth-first order, subsampled to $800$ stimuli) is refactorized: NMF is refitted $5$ times from different random initializations at that node's selected $K^*$ ($300$ iterations, mini-batches of $1{,}024$, scikit-learn's default stopping rule); the connection factors are $\ell_2$-normalized, matched between every pair of runs by Hungarian assignment on cosine similarity, and the mean matched similarity is reported over all off-diagonal pairs. Rank sensitivity additionally compares each factor at $K^*$ to its best match at $K^*\!\pm\!1$, with the factors at each rank averaged over $2$ seeds after Hungarian alignment; a layer's value is the mean over its factors.

\textbf{Causal reconstruction.} Applies to fully connected nodes of the two MLP traces (Appendix~\ref{appx:eval}). The signed reconstruction $W_\mathrm{stim} \Lambda H_\mathrm{conn}^\top - W^-_\mathrm{stim}\Lambda^- H^{-\top}_\mathrm{conn}$ is de-normalized by multiplying back the per-stimulus activation norm and dividing out the stimulus weight, giving $\hat{z}$; a forward hook replaces the layer's output with $\hat{z}$ plus the layer bias, and the rest of the model runs unchanged. At the root all active stimuli are evaluated; at deeper nodes the top $2{,}000$ stimuli by incoming trace weight are used, since those are the stimuli the node is responsible for. We report the causal reconstruction $R^2$ (between $\hat{z}$ and the bias-free pre-activation $z$) and the absolute cross-entropy gap; the raw loss ratio is recorded but is dominated by samples whose real loss is near zero, so a floored variant is also stored. Two references bracket the result at the output node: the exact pre-activation ($R^2 = 1$, the ceiling) and the $R^2$ of a rank-matched NMF of $J^+$ refit from random initializations with $300$ iterations (floor; median over $3$ refits; not injected).

\textbf{Separability.} All separability measurements read the top-2 fingerprint slice. Fingerprints and each activation baseline are $\ell_2$-normalized per stimulus and scored on the digit labels for the two parity models and on the class (ImageNet: category) labels otherwise; we report the silhouette score and $3$-fold cross-validated $k$-NN accuracy ($k \le 5$, reduced when a class is small; $k$-NN saturates near ceiling for every code, so the discriminating measure is the silhouette).

We run two comparisons. The first is against the network's \emph{penultimate activations}, the representation ordinarily used for this purpose at its native dimension (see Fig.~\ref{fig:fig4}).
The second is against a \emph{full-concatenation} baseline that stacks the inputs of every traced layer, from the network input on---convolutional maps average-pooled over space, attention inputs averaged over tokens---which tests whether the fingerprint's advantage comes merely from drawing on many layers; this baseline is compared at native, PCA-matched dimension, and random projection matched dimension (see Fig.~\ref{fig:figP}).
Matching dimension in each case ensures neither representation gains an advantage from raw dimensionality.
\begin{figure*}
    \centering
    \includegraphics[width=\linewidth]{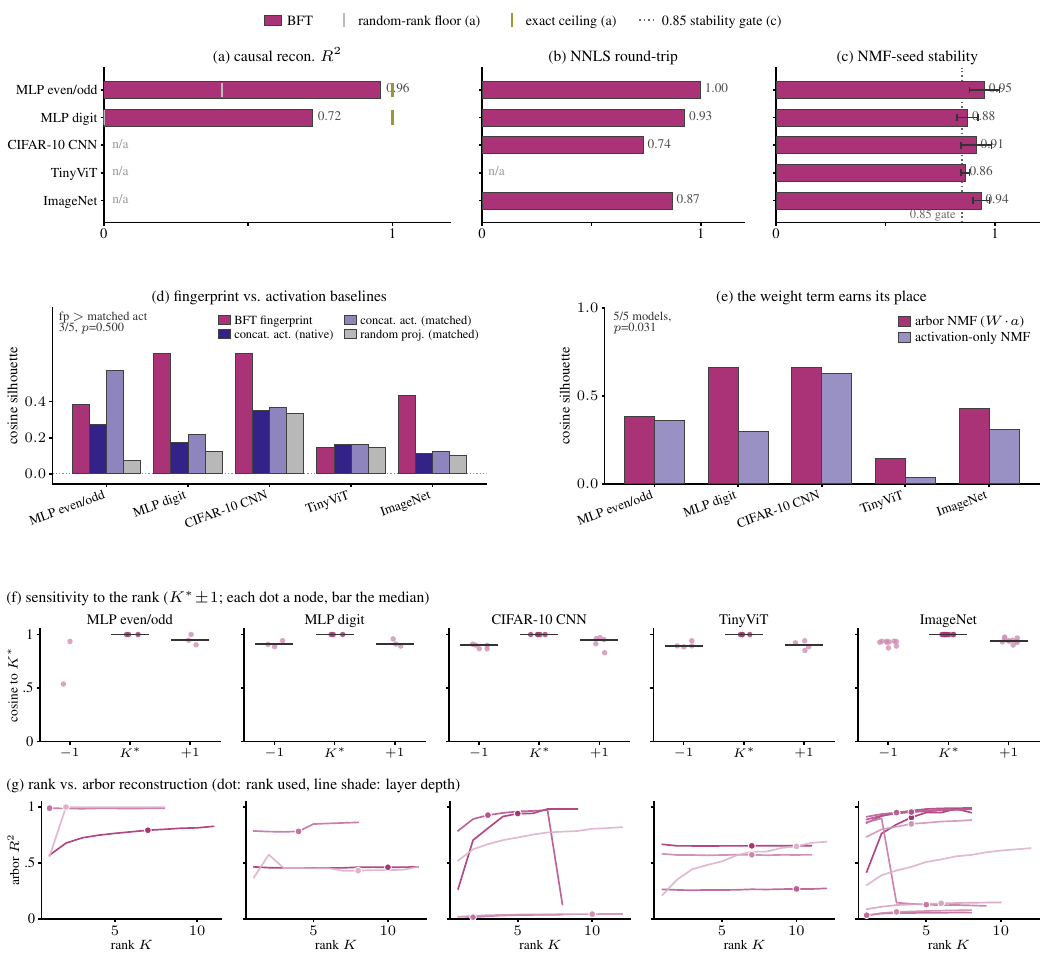}
    \caption{\textbf{Cross-model validation: the decomposition is faithful, the fingerprint is separable, and the factors do not depend on the exact rank---on every model.}
    \textbf{(a)} Causal reconstruction $R^2$ (median over reconstructable nodes), bracketed by a random-rank floor and the exact ceiling (tick marks).
    \textbf{(b)} NNLS round-trip fidelity (median cosine of the traced stimuli re-projected onto the fixed factors).
    \textbf{(c)} Stability of the factors across NMF seeds (mean matched cosine; error bars are $\pm1$ SD over the traced layers), all per-model means above the $0.85$ gate (means $0.86$--$0.95$; layer mean $0.92\pm0.06$ over all $25$ traced layers); ``n/a'' marks a metric a model genuinely cannot supply.
    \textbf{(d)} Cosine silhouette of the BFT fingerprint vs the network's full activations (digit labels on the parity models) (at native, PCA-matched, and random projection-matched dimensions)---against the PCA-matched activations the fingerprint is the more separable code on the three class models, but not on the two parity models ($3$ of $5$, sign test $p=0.5$; Appendix~\ref{appx:stats}).
    \textbf{(e)} The arbor factorization is more separable than the activation-only one: silhouette of an NMF of the same rank and stimulus weighting on the arbor vs on the activations alone; the advantage is largest on the digit MLP ($0.37$), small on the even/odd MLP and the CIFAR-10 CNN ($0.02$ and $0.04$), and never reverses (all five models favor the arbor, one-sided Wilcoxon $p=0.031$, mean advantage $0.13$).
    \textbf{(f)} Re-running the factorization at $K^{*}\pm1$ recovers nearly the same factors (cosine to the $K^{*}$ factors; each dot a layer, bar the median), one panel per model. \textbf{(g)} In-sample arbor reconstruction $R^2$ against rank $K$ for every layer (one node per layer, random initialization) (dot: the rank used; line shade: layer depth)---the chosen rank sits on a plateau, not a cliff.}
    \label{fig:figP}
\end{figure*}


\textbf{Weight-term control.} For every node of the fingerprint slice, NMF is fitted from random initialization on the clipped activation-only matrix, matched node for node---same rank, same stimulus weighting on the activation side---and the separability of the concatenated activation-only loadings is compared to that of the fingerprint.

\textbf{Causal pruning.} Whether a traced circuit is causally responsible for its class, rather than merely correlated with it, is tested by pruning the connections BFT marks most important for a class and measuring the effect on that class against the others. For a target class each output factor's selectivity is the ratio of its mean loading on the class to its mean loading on the other classes. A connection of the output layer is scored by the selectivity-weighted sum of the output layer's excitatory and inhibitory connection factors (the weights of each sign normalized to sum to one); below the output layer the score follows one chain, from the child of the most selective factor through each node's dominant factor and the child traced from it, and is the sum of that node's dominant excitatory and inhibitory connection factors. Scores are min-max normalized within each layer; we then zero the top fraction $\rho$ of connections and score the pruned network per class on the held-out test set, sweeping $\rho\in\{0.02, 0.05, 0.1, 0.2\}$ (the even/odd sweep continues to $0.5$). Two matched controls remove the same number of connections: the \emph{bottom} of the same BFT ranking (the least-important weights) and a uniformly random draw at matched sparsity (averaged over random draws). The protocol runs identically on the even/odd MLP, the digit MLP and the CIFAR-10 CNN (Fig.~\ref{fig:fig2}e, Fig.~\ref{fig:figB}d, Fig.~\ref{fig:fig3}f), with bystander accuracy averaged over the unpruned classes: the even/odd sweep is repeated over the five trained seeds and both classes, the ten-class sweeps run on the seed-0 model over all ten target classes. Convolutional layers are pruned at the same per-weight level, ranking the entries of each kernel flattened to $(C_\mathrm{out}, C_\mathrm{in}\,k_H k_W)$. The ViT is not pruned (the attention arbor is not wired for ablation). On the ImageNet model (Fig.~\ref{fig:fig8}c) the prunable pool is exactly the traced squeeze spine, for every ranking, so the baselines compete on the same weights; per-category accuracy takes the argmax over all $1000$ logits and maps predictions and labels through the category table (a non-focus prediction counts as wrong), evaluated on a fixed random subsample of at most $50$ validation images per category, over the eight category observations.

\textbf{Purity.} For a factor $k$ with stimulus loadings $w_{s,k}$ and true stimulus classes, we define its \emph{class purity} as the largest share of the factor's total loading held by any single class,
\begin{equation}
\mathrm{purity}(k) = \max_c \frac{\tfrac{1}{|c|}\sum_{s\in c} w_{s,k}}{\sum_{c'} \tfrac{1}{|c'|}\sum_{s\in c'} w_{s,k}},
\end{equation}
which can be aggregated over factors weighted by their informativity $\lambda_k$:
\begin{equation}
\overline{\mathrm{purity}} = \frac{\displaystyle\sum_k \lambda_k \max_c \frac{\mu_{c,k}}{\sum_{c'}\mu_{c',k}}}{\displaystyle\sum_k \lambda_k}, \qquad \mu_{c,k}=\frac{1}{|c|}\sum_{s\in c} w_{s,k}.
\end{equation}

A factor concentrated on one class has purity near $1$; a factor whose loading is spread over classes has low purity. We call $1/n_\mathrm{classes}$, the share each class would hold if a factor's loading were spread uniformly, the chance level of purity. Purity is always at least this value, and because it takes a maximum over classes, its expected value under a random labeling is higher. Where we test purity for significance (Appendix~\ref{appx:stats}; Fig.~\ref{fig:figR-imagenet}c), we therefore compare it against a shuffled-label null rather than against chance.

\textbf{Color spread.} To quantify how color-coherent a factor's driving stimuli are (Fig.~\ref{fig:fig3}e, and the per-factor numbers below Fig.~\ref{fig:fig3}c), each of a factor's top stimuli is reduced to its mean RGB color, a single point in the unit color cube $[0,1]^3$. The color spread is the mean Euclidean distance between all pairs of these points: it is exactly $0$ when every top stimulus has the same mean color (a one-color factor) and grows as the top set spreads across colors, up to a maximum of $\sqrt{3}$ along the black--white diagonal of the cube. As a reference, a random set of top stimuli of the same size, drawn from the pooled top stimuli of all factors of the tree (mean over $300$ draws), scores $\approx0.26$; the per-layer value is the mean over that layer's factors.

\subsection{Statistical Reporting}
\label{appx:stats}

This subsection states how every reported number's uncertainty and every significance claim is computed. All confidence intervals and tests are computed from the recorded outputs of each BFT run; none requires re-running the method.

\textbf{Number of runs.} The two MLPs, CIFAR-10 CNN, and the ViT are each trained with five model seeds ($0$--$4$). For ImageNet, we use a single pre-trained model. Every per-model number reported in the main text and figures is computed on the seed-$0$ model, so that the trace, its circuits and its fingerprint all refer to one consistent decomposition; the exceptions are the pruning experiments on the $8\!\times\!4\!\times\!2$ MLP (Fig.~\ref{fig:fig2}e, Appendices~\ref{appx:baselines} and~\ref{appx:tau}), which are repeated over all five seeds. The NMF initialization \texttt{nndsvda} (Appendix~\ref{appx:nmf-settings}) is deterministic, and although the mini-batch solver consumes its random seed beyond initialization (batch sampling), refits across NMF seeds reproduce the factorization on our arbors nearly exactly---so the absence of NMF-seed variance is an empirical property of these arbors, not a guarantee by construction. The stability check described earlier therefore forces random NMF initializations to measure genuine sensitivity, and is the source of the error bars on Fig.~\ref{fig:figP}c.

\textbf{Bootstrap confidence intervals.} Every silhouette, within-class cosine, and layer purity reported with a bracketed interval carries a $95\%$ percentile bootstrap confidence interval obtained by resampling the traced stimuli with replacement $2{,}000$ times and recomputing the statistic on each resample. The error bars drawn in the figures come from the same procedure with $1{,}000$ (silhouettes) and $800$ (purity) resamples. For a comparison between the fingerprint and the network's activations on the same stimuli (Fig.~\ref{fig:fig4}d--i), the two codes are resampled with one shared draw of stimulus indices, so the interval on their difference is a proper paired interval; we also report the fraction of resamples in which the fingerprint wins. On the native-dimension comparison of Fig.~\ref{fig:fig4}, the fingerprint's cosine silhouette is $0.67$ ($[0.65,0.68]$) against $0.36$ ($[0.35,0.37]$) on CIFAR-10 (paired advantage $0.31$, $[0.29,0.31]$) and $0.43$ ($[0.41,0.47]$) against $0.21$ ($[0.20,0.23]$) on ImageNet (advantage $0.23$, $[0.21,0.24]$), ahead in every one of the $2{,}000$ resamples on both datasets. Silhouette is the cosine silhouette of Appendix~\ref{appx:validation}; purity is the $\lambda$-weighted class purity of the layer.

\textbf{Cross-model significance.} The universal claim is the weight-term control (Fig.~\ref{fig:figP}e): the arbor factorization out-separates the rank-matched activation-only factorization, matched node for node, on all five models ($0.38$ vs $0.36$, $0.67$ vs $0.30$, $0.67$ vs $0.63$, $0.15$ vs $0.04$, $0.43$ vs $0.31$); a one-sided Wilcoxon signed-rank test over the five paired silhouettes gives $p = 0.031$, which equals the smallest value attainable at $n = 5$ and matches a sign test on the same five pairs. The fingerprint-vs-activations comparison (Fig.~\ref{fig:figP}d) is not universal at matched dimension: against the PCA-reduced full activation stack the fingerprint wins on the three class models ($0.67$ vs $0.22$, $0.67$ vs $0.37$, $0.43$ vs $0.12$) but loses on the $5$-dimensional even/odd fingerprint ($0.38$ vs $0.57$) and narrowly on the TinyViT ($0.15$ vs $0.16$), so the paper claims that advantage for the convolutional models, where it holds in every bootstrap resample, rather than across all five. The logits themselves are reported for completeness but excluded as a ``representation'': trained on exactly the evaluation labels, they are the decision itself and beat every code at the output layer ($0.86$--$1.00$ on the MLPs).

\textbf{Purity against a shuffled-label null.}
We test the output-layer $\lambda$-weighted purity against a shuffled-label null: the stimulus labels are permuted $2{,}000$ times and the purity recomputed, giving a null distribution whose upper tail is the significance threshold. On both convolutional models the observed output-layer purity ($0.51$ on CIFAR-10, $0.57$ on ImageNet) exceeds every one of the $2{,}000$ shuffled-label draws (null means $0.13$ and $0.18$; $p < 0.001$).

\textbf{Support-overlap permutation test.} The claim that the two even/odd circuits recruit near-disjoint hidden units, and the opposite claim that the ten digit circuits are distributed and shared, are each tested by a within-row permutation null (Fig.~\ref{fig:figA}c, Fig.~\ref{fig:figB}c): each circuit's unit-support vector over the first hidden layer's units is permuted across units $20{,}000$ times, holding its mass distribution fixed, and the mean pairwise support cosine recomputed. The support of an even/odd circuit is the connection mass of its $L_2$ node's excitatory factors on each unit's outgoing connections, weighted by each factor's share of $\lambda$; that of a digit circuit is the mass that its $L_2$ node's excitatory reconstruction, averaged over the $5\%$ of stimuli loading most on the node's dominant factor, places on each unit's outgoing connections. For the $8\!\times\!4\!\times\!2$ MLP the observed overlap $0.06$ falls below the null ($0.53 \pm 0.18$) with $p = 0.014$ (circuits more disjoint than chance); for the $40\!\times\!20\!\times\!10$ MLP the observed overlap $0.74$ exceeds the null ($0.58 \pm 0.01$) with $p < 10^{-4}$ (circuits more distributed than chance).

\textbf{Causal pruning.} The selectivity claim of Fig.~\ref{fig:fig2}e---that pruning a class's BFT connections removes that class and not the other---is tested on the paired target-versus-bystander accuracy drop at $\rho = 0.2$ over the $10$ seed$\times$class observations (Appendix~\ref{appx:validation}). The target class drops far more than the bystander (mean drops $0.99$ vs $-0.01$), a two-sided Wilcoxon signed-rank test giving $p = 0.002$. That BFT localizes the class better than the random and BFT-identified low-importance baselines is tested on each method's mean target-class accuracy drop over the swept fractions (Wilcoxon over the same $10$ observations): the BFT ranking removes more target accuracy than random selection and than its own least-important end (both $p = 0.002$, the smallest value attainable at $n=10$). The two classes of a seed are evaluated on the same model and are not independent observations; every difference has the same sign in all ten, so with the seed as the unit each of the three tests gives $p = 0.0625$, the smallest value attainable at $n=5$.

\begin{figure*}[tp]
    \centering
    \includegraphics[width=\linewidth]{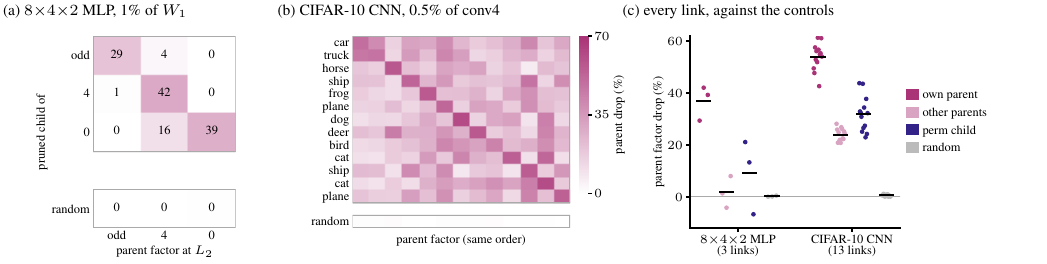}
    \caption{\textbf{A traced link is a real connection: pruning a child's top weights hits its own parent factor hardest.} \textbf{(a)} $8\times4\times2$ MLP, L2$\to$L1: relative drop (\%) of each L2 parent factor's output on its dominant stimuli after pruning the $1\%$ of $W_1$ that each L1 child ranks highest (rows), and after pruning as many random weights (bottom row). \textbf{(b)} The same for the CIFAR-10 CNN, classifier$\to$conv4 at $0.5\%$ of conv4; rows and columns are the $13$ root factors, named by the class they load on most. \textbf{(c)} Per link: drop of the own parent factor, mean drop of the other parent factors, drop of the own parent when the child is refit on permuted stimulus weights (perm, mean over refits), and random pruning; bars are means. Own parent $37\%$ vs $9\%$ perm and $0\%$ random in the MLP, $54\%$ vs $24\%$ other parents, $32\%$ perm and $1\%$ random in the CNN.}
    \label{fig:figR-links}
\end{figure*}

\begin{table*}[tp]
\centering
\caption{Links between consecutive factorizations (mean over links; MLP entries are L3$\to$L2 / L2$\to$L1 where two are given). M2 prunes $1\%$ of the child's layer ($0.5\%$ on the CNN). Higher is better for every measure; BFT (bold) is best in every entry.}
\label{tab:links}
\small
\begin{tabular}{@{}llll@{}}
\toprule
 & $8\!\times\!4\!\times\!2$ MLP & $40\!\times\!20\!\times\!10$ MLP & CIFAR-10 CNN \\
\midrule
links tested & 5 & 24 & 13 (classifier$\to$conv4) \\
M1 held-out AUC, BFT vs perm & \textbf{1.00} / \textbf{0.93} vs 0.50 / 0.49 & \textbf{0.89} / \textbf{0.77} vs 0.43 / 0.47 & \textbf{0.95} vs 0.45 \\
M2 own drop, BFT vs perm vs random & \textbf{0.37} vs 0.09 vs 0.00 (L1) & \textbf{0.08} / \textbf{0.21} vs 0.06 / 0.18 vs 0.00 & \textbf{0.54} vs 0.32 vs 0.01 \\
M2 specificity, BFT vs perm & \textbf{0.35} vs 0.00 (L1) & \textbf{0.03} / \textbf{0.05} vs 0.01 / 0.00 & \textbf{0.30} vs 0.01 \\
\bottomrule
\end{tabular}
\end{table*}

On the ten-class settings the same tests run over the $10$ class observations per model (Fig.~\ref{fig:figB}d, Fig.~\ref{fig:fig3}f). Pruning the most-important $2\%$ of weights collapses the target class completely ($0.96\to0.00$ on the digit MLP, $0.90\to0.00$ on the CIFAR-10 CNN), while pruning the least-important $2\%$ changes it by less than $0.01$; the most-important ranking removes more target accuracy than the least-important one and than random in every single observation (Wilcoxon on the paired target-drop AUC, $p=0.002$ for both comparisons on both models). The damage is concentrated on the target class but, at ten classes, no longer confined to it: the target drop exceeds the bystander drop in every observation (Wilcoxon at $\rho=0.2$: $p=0.002$ on both models), yet bystander classes take substantial collateral damage at the fractions that kill the target, unlike the two-class setting. This is expected given how entangled the classes become two layers below the classifier (Fig.~\ref{fig:fig3}d).

On the ImageNet spine the specificity vanishes entirely while the ranking stays causal: target and bystander drops are statistically indistinguishable over the eight category observations (Wilcoxon $p = 0.97$; both collapse at $\rho=0.02$), but the most-important end removes far more target accuracy than random pruning of the same pool (target-drop AUC, Wilcoxon $p = 0.008$) and than the least-important end (paired $t$-test $p = 0.014$; three of the eight paired differences are exactly zero and the other five agree in sign, so the exact Wilcoxon test gives $p = 0.0625$, the smallest value it can reach here), whose per-category sweeps are bimodal: three categories collapse at the first fraction, five persist through the full sweep.

\subsection{Links Between Layers}
\label{appx:links}

BFT links a parent factor $k$ at layer $l$ to its child node at layer $l-1$ only through the stimulus weights $\boldsymbol{\pi}$ (§\ref{sec:backward}). We test whether the child then sits on the connections that the parent factor reads and causally drives that factor, or whether it could be a disjoint subnetwork that merely responds to the same stimuli. Each child is compared against \emph{perm} controls, children refit by the same pipeline (on $J^+$ only in the digit MLP and the CNN) with the same $\boldsymbol{\pi}$ permuted over stimuli (same weight distribution, wrong stimuli), and against pruning random weights. Two measures are reported. \emph{M1} (held-out) refits the child on $J^+$ on a label-stratified $70\%$ of the stimuli, fits each held-out stimulus's arbor onto the child's connection basis by NNLS, and reports the AUC with which the fit $R^2$ separates the stimuli the parent factor dominates from the rest. \emph{M2} (causal) prunes the top weights of layer $l-1$ ranked by the child's connection factors, reruns the network, re-projects the parent arbor onto the fixed parent factors, and measures the relative drop of each parent factor's contribution on its dominant stimuli; its specificity is the drop of the own parent factor minus the mean drop of the other linked factors of the parent layer; both measures use the links with at least $20$ dominant stimuli. The number of perm refits per link depends on the cost of a fit: $20$ and $5$ (L3$\to$L2 and L2$\to$L1) in the $8\!\times\!4\!\times\!2$ MLP, $10$ and $3$ in the digit MLP and $2$ in the CNN for M2; $10$ and $3$, $5$ and $2$, and $1$ for the held-out refits of M1.

Fig.~\ref{fig:figR-links} shows the drop of every parent factor for every pruned child (M2) in the $8\!\times\!4\!\times\!2$ MLP and the CNN.

In every model and every link where the measure is defined, the child routed by the actual $\boldsymbol{\pi}$ beats the children routed by permuted $\boldsymbol{\pi}$ on the held-out measure (Table~\ref{tab:links}). The held-out measure needs at least $20$ held-out stimuli that the parent factor dominates, so the M1 entries are means over $7$ of $8$ and $10$ of $16$ links in the digit MLP and over $10$ of $13$ in the CNN. At the root of the $8\!\times\!4\!\times\!2$ MLP the two dominant sets are complements, so a control's two AUCs are $x$ and $1-x$ ($0.92$ and $0.08$ for the permuted children) and their mean of $0.50$ is fixed by construction; BFT reaches $1.00$ on both links. The causal link is strong in the $8\!\times\!4\!\times\!2$ MLP, where pruning the $1\%$ of input-layer weights a child ranks highest removes $29$--$42\%$ of its own parent factor's output against at most $0.5\%$ for random weights, and in the CIFAR-10 CNN, where the $0.5\%$ of conv4 weights a child ranks highest remove $54\%$ of its own classifier factor's output against $21$--$28\%$ for the other factors and $1\%$ for random weights. It is weak in the $40\!\times\!20\!\times\!10$ MLP: the own parent factor is the one hit hardest in only $3$ of the $11$ tested L2$\to$L1 links (pruning needs at least $20$ stimuli that the parent factor dominates in the whole population, which $11$ of the $16$ links have, against $10$ for the held-out measure), because most of a child's top weights are weights that every factor of the layer depends on; the routing there is also soft, and the hidden layers are narrow ($20$ units at L2).

\subsection{Sub-Circuit Pruning}
\label{appx:subcircuit}

\begin{figure*}[t]
    \centering
    \includegraphics[width=\linewidth]{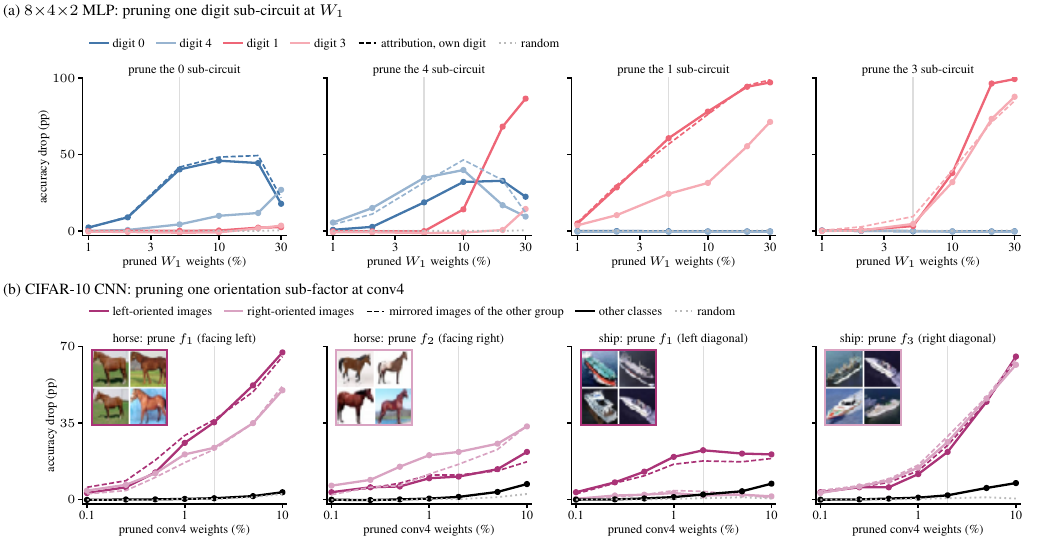}
    \caption{\textbf{Pruning a sub-circuit degrades the subgroup it loads on most and spares the other classes.} \textbf{(a)} $8\times4\times2$ MLP: accuracy drop per digit after pruning the input-layer weights ranked by one digit sub-circuit, against the fraction pruned (solid); dashed, the digit-conditioned mean $|W a|$ attribution for the own digit; dotted, random pruning (largest drop over digits). At $5\%$ (grey line) the $0$, $4$ and $1$ sub-circuits cost $40$, $35$ and $61$ points on their digit and $4$, $19$ and $24$ on its sibling; the $3$ sub-circuit is not separable from the $1$. \textbf{(b)} CIFAR-10 CNN: accuracy drop on the left- and right-oriented test images of the horse and ship classes (solid; dashed, the mirrored images of the other group, which show the same orientation) and on the other classes, after pruning conv4 weights ranked by one orientation sub-factor (insets: its top images). At $2\%$ (grey line), pruning the left-facing horse factor $f_1$ costs $36$ / $23$ points on left / right horses (mean of solid and dashed) and $0.6$ on other classes, and the ranking reverses for $f_2$; the ship's $f_1$ is nearly clean ($20$ vs $3$).}
    \label{fig:figR-subcircuits}
\end{figure*}

A sub-circuit is a factor below a class circuit together with its subtree (§\ref{sec:backward}); a weight's importance for it is, in the MLP, the arbor mass its excitatory and inhibitory factors reconstruct on that weight (each factor's connection factor times its summed loading) and, in the CNN, the sum of the sub-factor's excitatory connection factor and the inhibitory connection factor of the same index. We prune the top fraction of a layer's weights by this importance and measure the accuracy on the subgroups.

\textbf{MLP.} In the $8\!\times\!4\!\times\!2$ even/odd MLP each factor of a class subtree is named by the digit that holds at least $60\%$ of its loading mass within the class; the labels name factors but never enter the trace. The sub-circuit of digit $d$ is here the set of all factors named $d$ in the subtree; for $1$ and $3$ these lie inside a single input-layer node, since the odd circuit does not divide at $L_2$. Pruning $5\%$ of the input-layer weights ranked by the sub-circuit of digit $d$ costs, in accuracy points on $d$ and on its sibling: $0$: $40$ / $4$; $4$: $35$ / $19$; $1$: $61$ / $24$; $3$: $5$ / $3$. Ranking instead by the whole branch below the $0$ or the $4$ factor of the even circuit (a factor and its subtree, as on the CNN) gives $33$ / $5$ for $0$ and $34$ / $34$ for $4$. At this fraction, pruning the $0$ or $4$ sub-circuit changes the odd digits by at most $1.4$ points (a gain), and random pruning of the same number of weights by at most $0.5$ points. A digit-supervised attribution baseline (digit-conditioned mean $|W a|$) gives the same pattern at $5\%$ ($0$: $42$ / $8$; $4$: $32$ / $16$; $1$: $57$ / $23$; $3$: $9$ / $34$), including the failure on $3$, which the $8$-unit hidden layer appears to route through the same weights as $1$.

\textbf{CNN.} In the CIFAR-10 CNN we find orientation-coded sub-factors without labels by a mirror test: the traced images and their horizontal mirrors are projected onto the tree, and a left/right pair is a pair of conv4 sub-factors whose loadings swap under mirroring. In the horse circuit, $f_1$ prefers left-facing and $f_2$ right-facing horses. The test groups are the class's $800$ held-out test images split by the ratio of their two loadings (top and bottom thirds), together with the same images mirrored, so that a group of one orientation and a group of the other contain the same pixels and an effect that tracks orientation cannot come from image content. The attribution baseline of the MLP has no counterpart here, since CIFAR-10 has no orientation labels to condition on.

Fig.~\ref{fig:figR-subcircuits} shows the full curves for all four digit sub-circuits and for the horse and ship pairs; Fig.~\ref{fig:subcircuits} of the main text shows the first panel of (a) and the third of (b).

The dissociation is partial (Fig.~\ref{fig:figR-subcircuits}b): at $5\%$ the left-facing horse sub-factor costs $52$ / $49$ points (original / mirrored group) on left- and $35$ / $35$ on right-oriented horses, against $67$ / $61$ and $55$ / $63$ for the whole horse circuit and at most $2$ for random weights; but it reverses when the ranking is swapped and follows the mirrored images. In the ship circuit one orientation sub-factor is nearly clean: pruning $2\%$ of conv4 weights by it costs $23$ / $18$ points on its orientation and $2$ / $4$ on the mirrored one. Pruning only the classifier cannot separate sub-factors: after global pooling all sub-factors of a circuit drive the same conv4 channels (cosine $\geq 0.98$), and they differ only in which input channel at which kernel position they use, so the sub-circuits live in the conv4 kernels.

\subsection{Pruning Baselines}
\label{appx:baselines}

We compare BFT's class ranking with standard importance rankings computed on the same traced stimuli of the target class and pruned by the paper's protocol: weight magnitude $|W|$ \citep{han2015learning}, weight $\times$ activation $|W a|$, the first-order Taylor score $|W\,\partial z_c / \partial W|$ of the target logit $z_c$ per stimulus \citep{molchanov2019importanceestimationneuralnetwork}, and the LRP relevance of each connection for the target logit \citep{bachPixelWiseExplanationsNonLinear2015}. The last three are also run in a class-contrastive form (target minus the other classes). Each baseline is ranked with BFT's per-layer normalization and globally, and the better of the two is reported. Specificity is the mean relative target drop minus the mean relative bystander drop over a log-spaced grid of pruning fractions ($0.1$--$20\%$; $0.01$--$20\%$ on the CNN in the whole-network runs), on the paper's observations ($5$ seeds $\times$ $2$ classes for the even/odd MLP, $10$ classes otherwise); tests are paired Wilcoxon tests with $n = 10$ (for the even/odd MLP the two classes of a seed share a model; with the seed as the unit the smallest attainable value is $p = 0.0625$).

Fig.~\ref{fig:figR-baselines}a shows the class specificity of every ranking (BFT $0.73$, $0.23$ and $0.24$ on the even/odd MLP, the digit MLP and the CNN; $|W a|$ $0.89$, $0.25$ and $0.16$; Taylor $0.62$, $0.48$ and $0.22$; LRP $0.49$, $0.53$ and $0.28$; $|W|$ and random $0$), and panels b and c the $\tau$ sweep of Appendix~\ref{appx:tau}.

\begin{figure*}[tp]
    \centering
    \includegraphics[width=\linewidth]{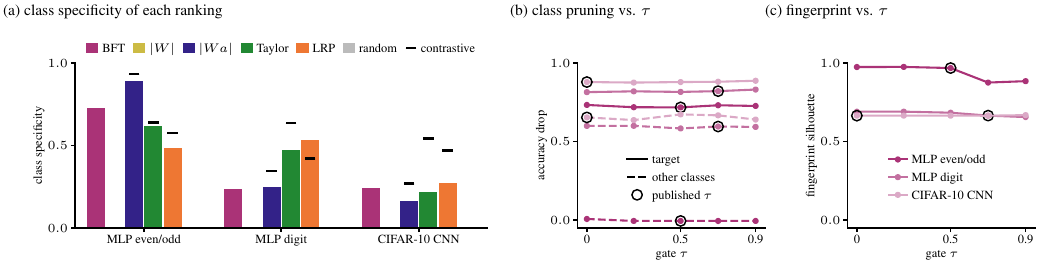}
    \caption{\textbf{BFT's class pruning is about as specific as weight $\times$ activation, and class pruning does not depend on the gate $\tau$, nor does the fingerprint up to each model's published $\tau$}. \textbf{(a)} Class specificity (mean relative target drop minus mean relative bystander drop over the pruning-fraction grid, whole network) of BFT and of the magnitude $|W|$, weight $\times$ activation $|W a|$, Taylor, LRP and random rankings on the same stimuli and protocol; ticks are the class-contrastive variants. $|W|$ and random are at $0$. \textbf{(b)} Target (solid) and bystander (dashed) accuracy drop of BFT class pruning, averaged over the fraction grid, for trees retraced at each $\tau$ (circles: the published $\tau$; darker to lighter: $8\times4\times2$ MLP, digit MLP, CIFAR-10 CNN). \textbf{(c)} Fingerprint silhouette of the same trees.}
    \label{fig:figR-baselines}
\end{figure*}

BFT is far more class-specific than magnitude and random pruning on every model ($p = 0.002$). It is about as specific as weight $\times$ activation, as Proposition~\ref{prop:scaled} leads one to expect: it beats plain $|W a|$ on the CNN ($p = 0.002$), ties it on the digit MLP, and on the even/odd MLP the global $|W a|$ ranking wins, presumably by cutting the target's output unit. In the whole-network protocol BFT ties Taylor and LRP on the CNN ($p = 0.16$ and $0.38$) and beats LRP on the even/odd MLP ($p = 0.004$); on the digit MLP Taylor and LRP are more specific, and the contrastive variants are more specific almost everywhere. Pruning one layer at a time, which rules out cutting the output unit, BFT ranks fifth to seventh of eight rankings in every layer where any ranking is class-specific and stays within $0.07$ of $|W a|$ (in the CNN's first layer no ranking exceeds $0.07$ and BFT is at $0$); in the CNN's top convolutional layer Taylor and LRP reach $0.85$--$0.91$ against $0.35$ for BFT. Gradient and relevance rankings of the target logit thus isolate one class better within a layer (LRP in every layer where a ranking is class-specific; Taylor in the CNN and the last layer of the digit MLP, while in the first layers of the two MLPs it is less specific than BFT, $0.01$ and $0.10$ against $0.20$ and $0.15$); BFT's factors are shared across classes and built from forward quantities only.

\subsection{Sensitivity to the Gate $\tau$}
\label{appx:tau}

We retrace the full trees at $\tau \in \{0, 0.25, 0.5, 0.7, 0.9\}$ with every other setting at its published value (the $8\!\times\!4\!\times\!2$ MLP on all five seeds, the digit MLP and the CNN on seed $0$; the CNN with one conv4 branch per circuit instead of three, which leaves the output circuits and their first sub-factors unchanged). Pruning drops are absolute accuracy drops averaged over a log-spaced grid of pruning fractions from $0.1$ to $20\%$ on every model.

The results the paper rests on are barely sensitive to $\tau$ (Fig.~\ref{fig:figR-baselines}b,c). The root is untouched by construction, and the circuits one level below match the published ones at cosine $0.90$--$1.00$ for every $\tau \leq 0.5$. Class pruning removes the same target accuracy at every $\tau$ ($0.72$--$0.73$, $0.81$--$0.83$ and $0.88$--$0.89$ on the three models), and the fingerprint silhouette moves by at most $0.03$, except on the $8\!\times\!4\!\times\!2$ MLP at $\tau \geq 0.7$ ($0.88$ against $0.97$), where the gate keeps fewer stimuli than a circuit carries. Only the deeper factors depend on $\tau$: two or more levels below the root they differ from the published ones by more than NMF-initialization noise (best-match cosine $0.66$--$0.94$ against $0.82$--$1.00$ across NMF seeds), and since a gated-out stimulus has zero loading, $\tau$ sets much of their class purity (CNN conv1--conv3: $0.17$--$0.18$ at $\tau = 0$, $0.75$--$0.83$ at $\tau = 0.9$). This partly explains why purity rises toward the input in the MLPs and falls in the convolutional models.

\subsection{ImageNet on Held-Out Images}
\label{appx:heldout}

The ImageNet tree was traced on the correctly classified validation images of two ImageNet classes per super-category. We freeze its top two levels (the root and its $16$ children, the fingerprint slice) and project held-out images onto it by the NNLS of Appendix~\ref{appx:nnls}, without any confidence or correctness filter. \emph{val\_rest} holds all $256$ other validation images of the $16$ traced classes, all misclassified at the fine level since the trace already uses every correctly classified one; \emph{val\_new} holds up to $250$ random validation images per category from its other ImageNet classes ($1{,}100$ images of $188$ classes; airplane and bicycle have none); \emph{train16} holds $100$ random training images per traced class, seen by the network but never by BFT. The \emph{root call} is the category with the largest $\lambda$-weighted root loading, each root factor taking the category it loads on most in the traced population; \emph{centroid} classifies by cosine to the traced category centroids. The network's top-1 prediction is mapped to the super-category, with predictions outside the eight counting as wrong. Chance is $1/8$.

Fig.~\ref{fig:figR-imagenet}a shows the accuracies with their intervals, and panels b and c the class mix of Appendix~\ref{appx:classmix}.

\begin{figure*}[tp]
    \centering
    \includegraphics[width=\linewidth]{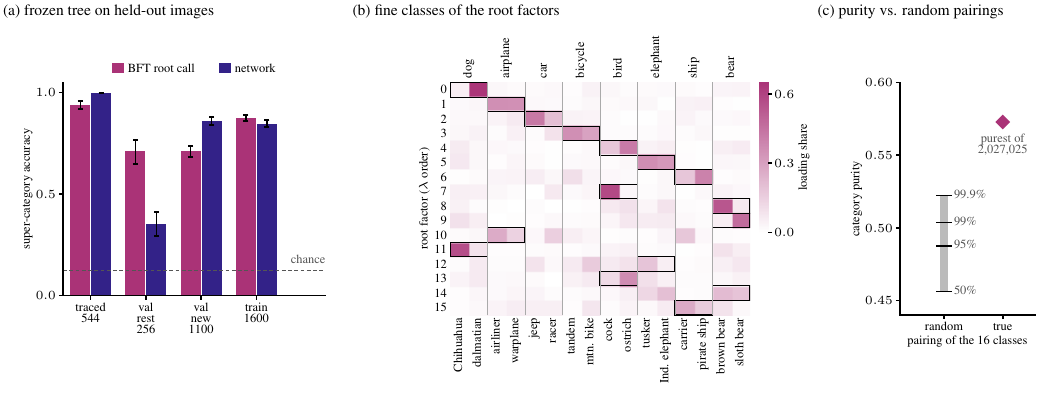}
    \caption{\textbf{The frozen ImageNet tree names the super-category of held-out images, and its root factors follow the true categories beyond their fine-class selectivity.} \textbf{(a)} Super-category accuracy of the frozen tree's root call and of the network's top-1 prediction on the traced images, the other validation images of the traced classes (val rest, all misclassified at the fine level), random validation images of untraced classes of the eight categories (val new) and training images of the traced classes (train); $n$ under each pool, error bars $95\%$ bootstrap intervals. \textbf{(b)} Share of each root factor's mean loading per fine class (rows sum to $1$, factors by decreasing $\lambda$), classes grouped by category; the box marks each factor's category. \textbf{(c)} $\lambda$-weighted category purity under random pairings of the $16$ classes into eight pairs (quantiles of all $2{,}027{,}025$ pairings; mean $0.46$) and under the true categories ($0.57$, the purest pairing, $p < 10^{-6}$).}
    \label{fig:figR-imagenet}
\end{figure*}

The frozen root factors name the super-category for $71.1\%$ of the held-out validation images ($964$ of $1{,}356$; the network $76.5\%$), and for $71.1\%$ ($182$ of $256$) of val\_rest, the misclassified images of the traced classes, for which the network names it in only $35.2\%$ of cases (over all $605$ held-out images that the network misclassifies at the fine level: $0.67$ against $0.47$). The fingerprint's separability advantage over the penultimate activations holds on held-out images (silhouette $0.23$ against $0.09$), while for classification the two are tied (centroid accuracy $0.73$ against $0.74$). On classes the trace never saw, the root call is $0.66$--$0.94$ on the other categories with untraced classes, but only $0.42$ on dog, whose $116$ untraced breeds land on the Chihuahua and dalmatian factors less than half the time: tracing two classes per category does not cover a category as varied as dogs.

\begin{figure*}[ht]
    \centering
    \includegraphics[width=0.9\linewidth]{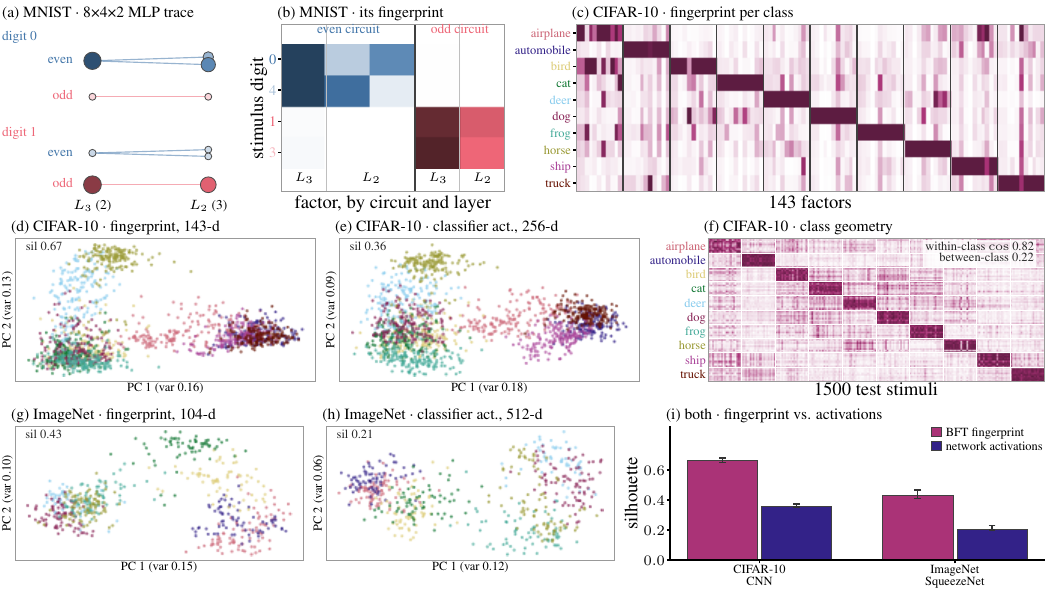}
    \caption{\textbf{Factor fingerprints capture class structure.} \textbf{(a,\,b)} Fingerprint on the legible 8$\times$4$\times$2 MLP, as a tree and as a matrix: mean loading per digit over the five factors of the tree's top two levels, grouped by circuit (blue even, red odd) and layer; each digit's loadings fall almost entirely within its own circuit.
    \textbf{(c)} CIFAR-10 CNN per-class mean fingerprint matrix; the largest share of each class's mass falls on its own circuit ($0.42$ against $0.08$ chance).
    \textbf{(d,\,e)} PCA of CIFAR-10 fingerprints and penultimate layer activations.
    \textbf{(f)} Pairwise cosine of the test fingerprints, sorted by class (within-class cosine $0.82$, 95\% bootstrap CI $[0.81,0.83]$, between-class $0.22$).
    \textbf{(g,\,h)} As (d,e) for ImageNet SqueezeNet super-categories.
    \textbf{(i)} The silhouette scores of (d,e) and (g,h) side by side, with $95\%$ stimulus-bootstrap CIs (error bars). Fingerprints cluster better on both convolutional models (further baselines in Appendix Fig.~\ref{fig:figP}d).}
\label{fig:fig4}
\end{figure*}

\subsection{ImageNet Class Mix}
\label{appx:classmix}

The output components align with the eight super-categories (§\ref{sec:imagenet}). A component that is selective for a single ImageNet class would look category-pure under any grouping of the classes, so we ask how each root component divides its loading between the two classes of its category, and whether the true grouping is purer than other groupings. For each component we take its mean loading per fine class, normalized to sum to $1$ over the $16$ classes (Fig.~\ref{fig:figR-imagenet}b); its category is the one with the largest share, and its \emph{split} is the smaller of its two fine-class shares in that category divided by their sum ($0$: one class only, $0.5$: both equally). The category share is the component's mean loading per category, normalized over the eight categories, so it is not the sum of the two class shares; it is $0.41$--$0.75$ for $15$ of the $16$ components and $0.25$ for the weaker of the two elephant components.

Five components are selective for one fine class (split $\leq 0.14$: both dog components, two of the three bear components and one bird component), while four load almost equally on both of their classes (split $\geq 0.45$: the stronger airplane and elephant components, the bicycle component and the third bear component). The $\lambda$-weighted largest fine-class share is $0.41$ (chance $1/16$), against a category purity of $0.57$ (chance $1/8$), and the $\lambda$-weighted split is $0.28$. To test whether the category purity exceeds what fine-class selectivity alone gives, we recompute it under every way of pairing the $16$ classes into eight pairs ($2{,}027{,}025$ pairings, enumerated exactly). Random pairings give a mean purity of $0.46$ ($99.9$th percentile $0.52$); the true pairing gives $0.57$ ($p < 10^{-6}$). The category alignment of §\ref{sec:imagenet} therefore reflects in part components that are selective for one class, but the grouping of the classes into the true categories is beyond what that selectivity explains.

\section{Fingerprint Separability}
\label{appx:fingerprints}

Collecting stimulus loadings across the tree's top two levels (§\ref{sec:fingerprint-def}) gives the \emph{factor fingerprint}: a vector that records how the network routes a given stimulus through its circuits. We ask whether that representation carries class structure.
On the simple 8$\times$4$\times$2 MLP the fingerprint is small enough to read directly: each digit has most loadings on the components of its own class circuit (Fig.~\ref{fig:fig4}a,b). The same structure holds on the CIFAR-10 CNN: averaged over a class's stimuli, the components with the highest loadings are those of the class's own circuit ($0.42$ against $0.08$ chance; Fig.~\ref{fig:fig4}c).

We then ask whether the fingerprint is a \emph{more} class-discriminative latent representation than the one ordinarily used for this purpose: the network's own penultimate activations. Compared directly at each code's native dimension, the fingerprint is the more separable of the two on both convolutional models: cosine silhouette $0.67$ against $0.36$ on CIFAR-10 and $0.43$ against $0.21$ on ImageNet, ahead in every one of the $2{,}000$ bootstrap resamples on both datasets (Fig.~\ref{fig:fig4}d,e,g--i; Appendix~\ref{appx:stats}).
Since the two representations have different dimensions, we repeat the comparison against the network's full activation stack---every traced layer, PCA-reduced to the fingerprint's dimension (Appendix~\ref{appx:validation}): the fingerprint stays clearly ahead on all three class models ($0.67$ against $0.37$ on CIFAR-10, $0.43$ against $0.12$ on ImageNet, $0.67$ against $0.22$ on the digit MLP; Appendix Fig.~\ref{fig:figP}d), so the advantage there is not an artifact of dimensionality. The comparison inverts only on the even/odd MLP, where the matched dimension is tiny: on the even/odd MLP, whose fingerprint has just $5$ dimensions, PCA concentrates the wide activation stack's class structure into those few components ($0.57$ against $0.38$), and the TinyViT is a near-tie ($0.16$ against $0.15$; Appendix~\ref{appx:stats}).

Running the same pipeline on activations alone, matched node for node at the same rank, is less separable on every one of the five models (one-sided Wilcoxon $p=0.031$; Appendix~\ref{appx:validation}, Appendix Fig.~\ref{fig:figP}e). By Proposition~\ref{prop:scaled}, the two differ mainly in that the arbor weights each input unit by how strongly the next layer reads it, which we expect to be the main source of the gain. This is notable because the layer below the output that the fingerprint draws on is far less class-specific than the output (see the purity analysis of the main text). Yet the tree extracts class-discriminative structure from it that the raw activations do not reveal, so the circuit organization is informative in its own right, not merely inherited from the class-specific output layer.

\section{Additional Figures}
\label{appx:figures}

The figures of this section extend those of the main text: the $8\!\times\!4\!\times\!2$ even/odd MLP (Fig.~\ref{fig:figA}), the digit MLP (Fig.~\ref{fig:figB}), the TinyViT (Fig.~\ref{fig:figG}), the CIFAR-10 CNN (Fig.~\ref{fig:figE}) and the ImageNet SqueezeNet (Fig.~\ref{fig:figN}), followed by the structure of the fingerprint (Fig.~\ref{fig:figfp-structure}) and its response to out-of-distribution inputs (Fig.~\ref{fig:figfp-ood}) on all five models.

\begin{figure*}
    \centering
    \includegraphics[width=\linewidth]{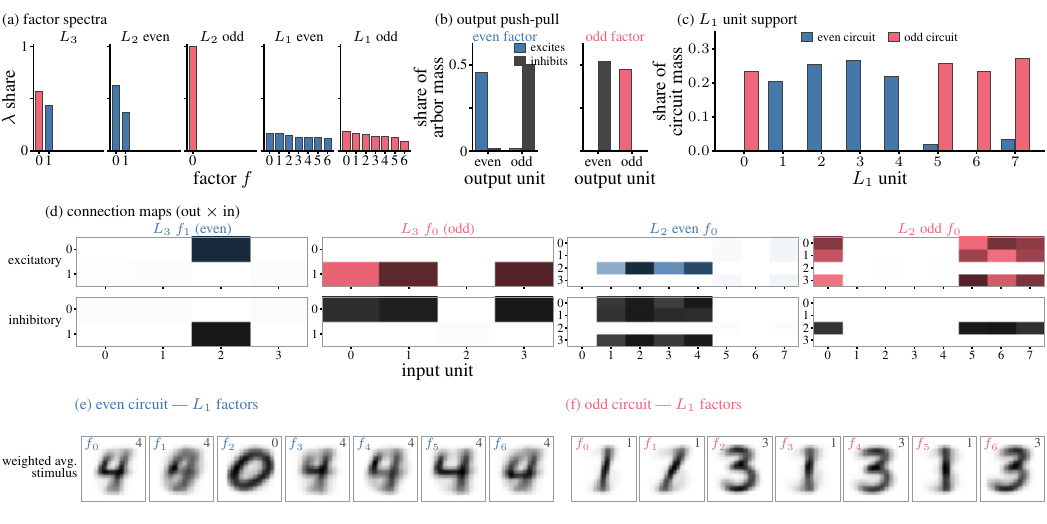}
    \caption{\textbf{BFT decomposition details for the 8$\times$4$\times$2 even/odd MLP.} \textbf{(a)} Informativity ($\lambda$) spectrum of every node of the trace.
    \textbf{(b)} Each output-layer factor's arbor mass, split into what it excites and what it inhibits: the even factor drives the even logit and suppresses the odd one, and vice versa, with excitation and inhibition of comparable magnitude.
    \textbf{(c)} How the two circuits divide the eight $L_1$ units (support cosine $0.06$, more disjoint than a within-row shuffle null of $0.53\pm0.18$, permutation $p=0.014$; Appendix~\ref{appx:stats}): units 1--4 are even-only, units 0 and 6 odd-only, and only units 5 and 7 carry both.
    \textbf{(d)} Connection maps (out $\times$ in) at $L_3$ and $L_2$: the inhibitory and excitatory maps occupy complementary connections: where one is strong, the other is weak.
    \textbf{(e,~f)} Weighted-average stimuli driving each of the $L_1$ factors: the mean input image, each stimulus weighted by the stimulus factor loadings (dark = high); the digit shown on the top right is the one the factor loads the most.}
    \label{fig:figA}
\end{figure*}

\begin{figure*}
    \centering
    \includegraphics[width=0.75\linewidth]{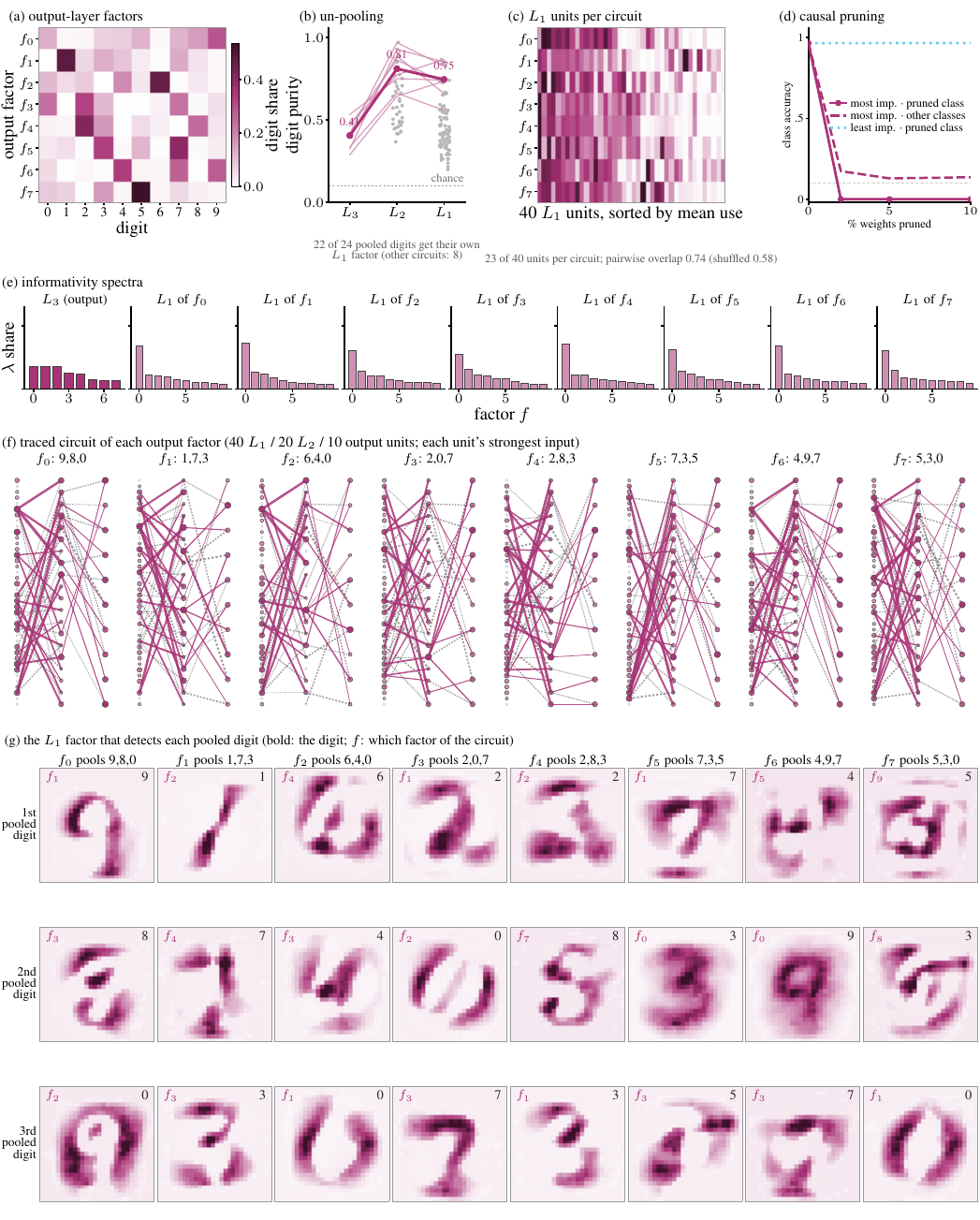}
    \caption{\textbf{Class circuits in the $784\to40\to20\to10$ digit MLP: the output layer factorizes into eight circuits that each pool several digits, and tracing a circuit to the pixels un-pools them---separates the digits the output component had merged.} \textbf{(a)} Per-digit loading of the eight output-layer factors; the largest digit share is only $0.29$--$0.54$, so no output factor is a digit detector. \textbf{(b)} Digit purity along each circuit (grey: every factor; thin lines: each circuit's purest factor; thick: their mean): the purest rises from $0.41$ at the output layer to $0.81$ at $L_2$ and $0.75$ at $L_1$ while the spread stays wide. Across the eight circuits, digits are pooled 24 times in total (three per circuit); $22$ of these poolings acquire a dedicated $L_1$ factor, against $8$ under another circuit's factors.
    \textbf{(c)} The circuits are distributed, unlike Fig.~\ref{fig:fig2}: $23$ of $40$ $L_1$ units per circuit, pairwise support overlap $0.74$, \emph{above} the $0.58\pm0.01$ shuffle null (permutation $p<10^{-4}$; Appendix~\ref{appx:stats}).
    \textbf{(d)} Pruning a circuit's weights in order of BFT importance drops its class faster than the other classes, and far faster than pruning the least-important weights of the same circuit at matched sparsity (shaded: spread over the ten target classes of the seed-$0$ model).
    \textbf{(e)} Informativity ($\lambda$) spectra of the output node and the $L_1$ node of every circuit.
    \textbf{(f)} Each circuit through the full network; of its $\approx1000$ edges, only each unit's strongest input is drawn.
    \textbf{(g)} For each circuit, the pixel arbor of the $L_1$ factor that best detects its first, second and third pooled digit (bold: that digit; $f$: which of the circuit's factors), e.g.,\ $f_3$ pools 2,\,0,\,7 and supplies a 2-, a 0- and a 7-detector.}
    \label{fig:figB}
\end{figure*}

\begin{figure*}
    \centering
    \includegraphics[width=\linewidth]{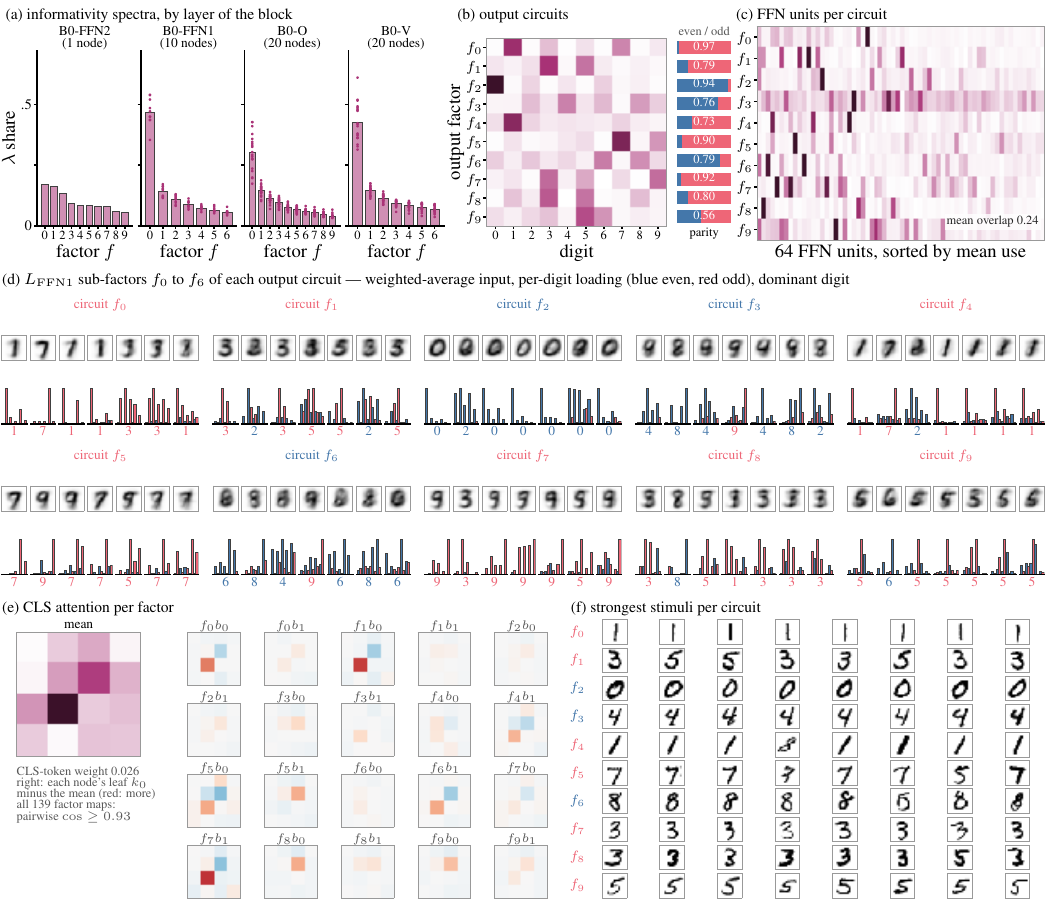}
    \caption{\textbf{The complete BFT trace of the single-block TinyViT ($d\ \mathbf{=32}$, 2 heads, feed-forward network (FFN) width 64) on MNIST even/odd.} The trace runs backward through B0-FFN2 $\to$ B0-FFN1 $\to$ B0-O $\to$ B0-V, with the attention layer entered through its attention-weighted effective token.
    \textbf{(a)} Informativity spectra of all 51 nodes, grouped by layer (bar: mean over the nodes of that layer, dots: individual nodes)---below the output layer every node is dominated by its first factor, while the output layer spreads over ten factors of similar weight.
    \textbf{(b)} The output layer splits into ten circuits, each dominated by one parity (share $0.73$--$0.97$; only $f_9$ is mixed, $0.56$) and by one or two digits, e.g.\ $f_0$ (odd; 1,\,7), $f_1$ (odd; 3,\,5), $f_2$ (even; 0), $f_5$ (odd; 7,\,9) and $f_6$ (even; 6,\,8)---factors pool visually similar digits inside a parity, as in Fig.~\ref{fig:fig2}.
    \textbf{(c)} The 64 FFN units each circuit recruits: distributed and partly shared (mean pairwise cosine $0.24$).
    \textbf{(d)} At $L_{\mathrm{FFN1}}$ each circuit splits into digit-specific sub-factors; their loading-weighted mean of the driving stimuli looks like the digit their loading profile names.
    \textbf{(e)} CLS attention per factor: the mean map (left) and each leaf factor's deviation from it. All 139 factor maps are near-identical (pairwise $\cos\geq 0.93$)---in this ViT the factors are distinguished by the value/FFN arbor, not by where attention points. \textbf{(f)} The eight strongest real stimuli of each output circuit.}
    \label{fig:figG}
\end{figure*}

\begin{figure*}
    \centering
    \includegraphics[width=0.8\linewidth]{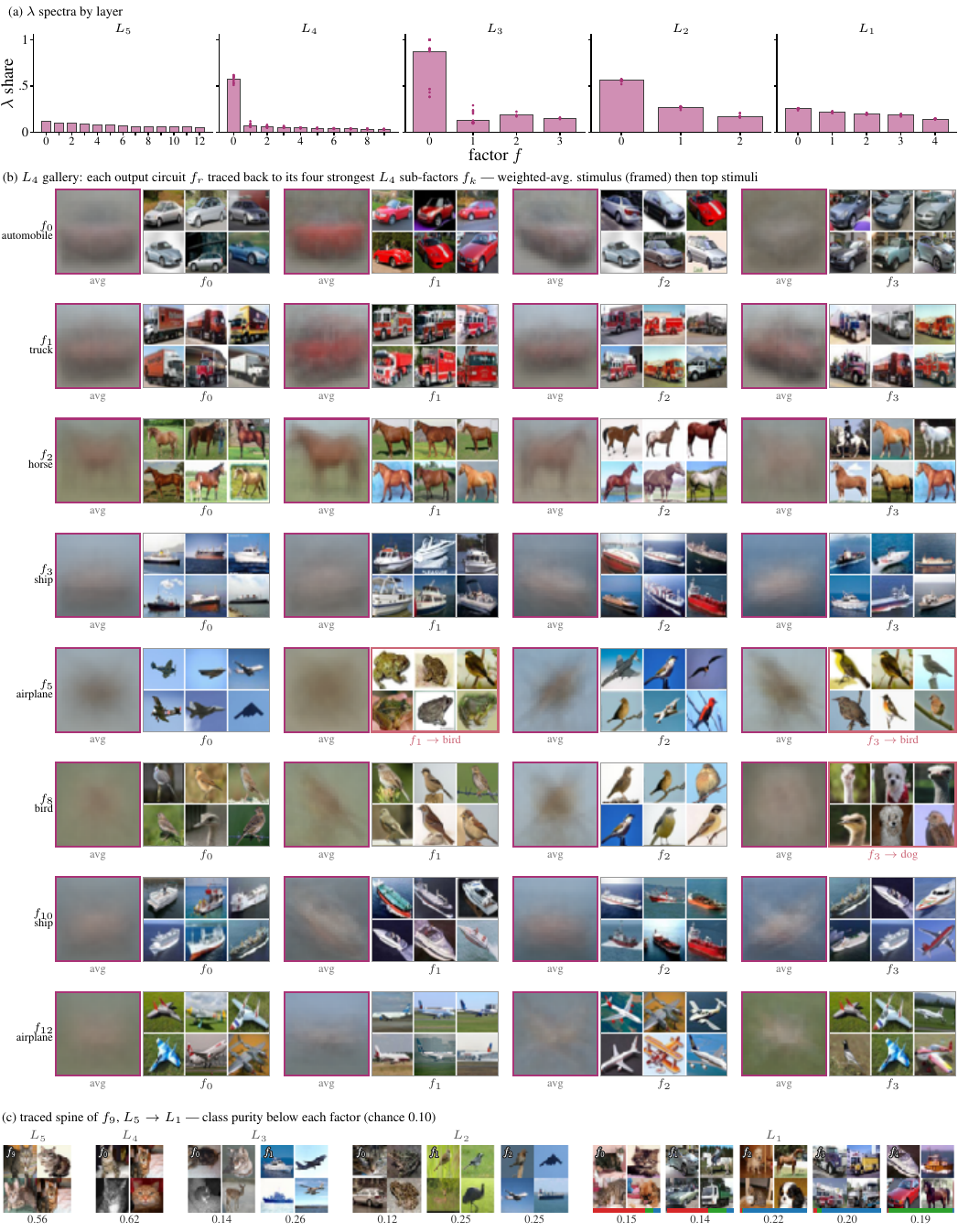}
    \caption{\textbf{The BFT trace of the CIFAR-10 CNN behind Fig.~\ref{fig:fig3}, in more detail.} \textbf{(a)} $\lambda$ spectra of all 131 nodes, grouped by layer: $L_1$ (pixels) to $L_5$ (classifier), as in Fig.~\ref{fig:fig3} (bar: mean over the nodes of that layer, dots: individual nodes).
    \textbf{(b)} Gallery: eight of the thirteen output circuits (those of the cat, deer, dog and frog classes are left out for space; all are in the explorer on the project page) $f_r$ traced back to their four strongest $L_4$ sub-factors $f_k$; every sub-factor is shown as its weighted-average stimulus (framed, the ``prototype'') then real top stimuli, with all factor labels below the images. Pink marks a sub-factor whose dominant class differs from the circuit's.
    \textbf{(c)} The traced spine of $f_9$ from the classifier ($L_5$) to $L_1$, class purity below each factor and the $L_1$ R/G/B input arbor as a colored strip.}
    \label{fig:figE}
\end{figure*}

\begin{figure*}
    \centering
    \includegraphics[width=\linewidth]{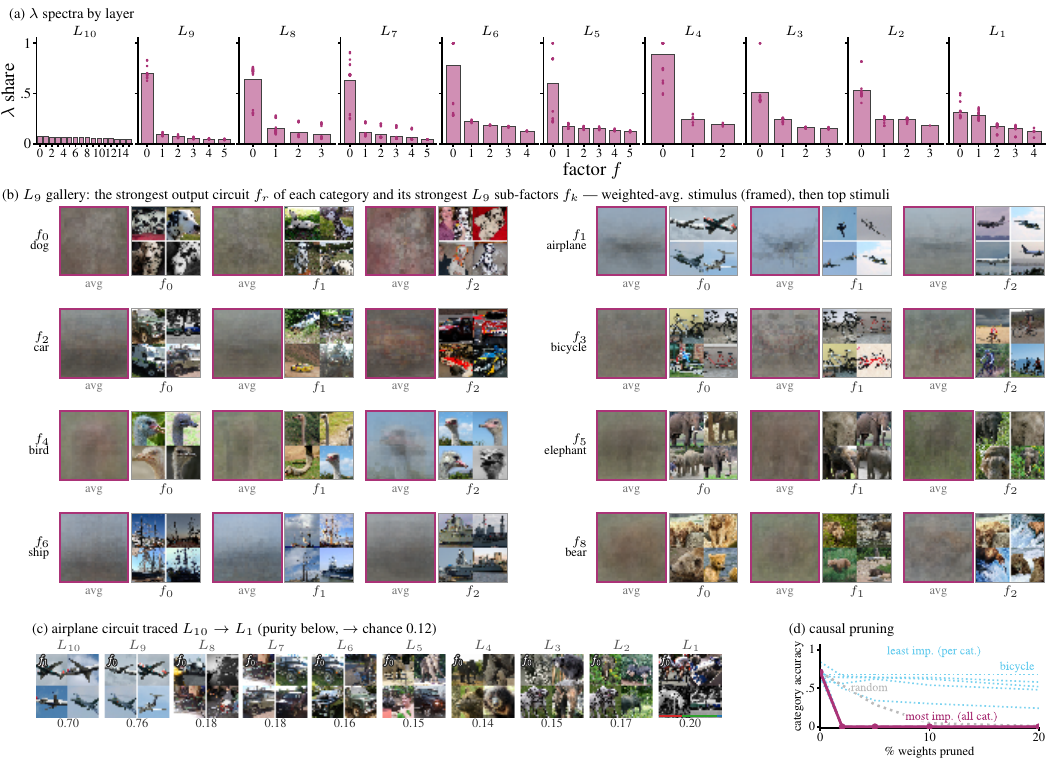}
    \caption{\textbf{The BFT trace of the ImageNet SqueezeNet behind Fig.~\ref{fig:fig8}, in more detail.} \textbf{(a)} $\lambda$ spectra of all 273 nodes, grouped by layer (bar: mean over the nodes of that layer, dots: individual nodes): below the output layer every node is dominated by one to three factors. \textbf{(b)} Gallery: the strongest output circuit $f_r$ of each category (eight of the sixteen circuits; all are in the explorer on the project page) traced back to its three strongest $L_9$ sub-factors $f_k$; every sub-factor is shown as its weighted-average stimulus (framed, the ``prototype'') then its real top stimuli, with all factor labels below the images. \textbf{(c)} One circuit (airplane) traced from the classifier ($L_{10}$) to $L_1$: class purity (below each factor) falls toward chance ($0.125$; $0.20$ at $L_1$) as the factors become shared, category-agnostic low-level features---the stereotyped airplanes at the top give way to generic textures. Layers are numbered $L_1$ (pixels) to $L_{10}$ (classifier), as in Fig.~\ref{fig:fig8}. \textbf{(d)} Causal pruning of the traced spine as in Fig.~\ref{fig:fig8}c, with the least-important ranking drawn per category.}
    \label{fig:figN}
\end{figure*}

\begin{figure*}
    \centering
    \includegraphics[width=\linewidth]{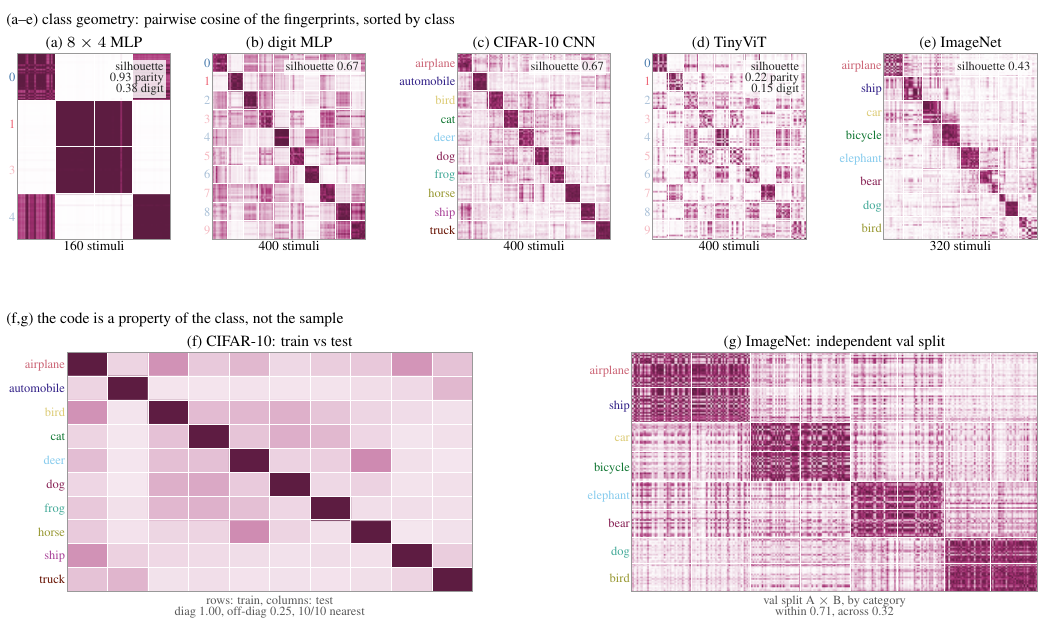}
    \caption{\textbf{The BFT fingerprint is a class-structured code that reproduces across samples, on every model.}
    \textbf{(a--e)} Pairwise cosine of the fingerprints, sorted by class, one matrix per model (a balanced subsample is drawn; the silhouette is computed on every traced stimulus (for the CIFAR-10 CNN, a fixed, class-balanced random subsample of $1{,}500$ of the $2{,}000$: $150$ of each class's $200$), so it matches the native-dimension numbers of Fig.~\ref{fig:fig4}): the block diagonal is the class structure. The two parity models report parity and digit silhouettes (8$\times$4$\times$2 MLP $0.93$/$0.38$, TinyViT $0.22$/$0.15$); the class models one each (digit MLP $0.67$, CIFAR-10 CNN $0.67$, ImageNet $0.43$). $95\%$ stimulus-bootstrap CIs (Appendix~\ref{appx:stats}): parity $[0.922,0.929]$ and $[0.21,0.22]$, digit $[0.36,0.41]$ and $[0.14,0.16]$; class $[0.66,0.67]$, $[0.65,0.68]$, $[0.41,0.47]$.
    \textbf{(f)} CIFAR-10 class centroids on train vs test (diagonal $1.00$, off-diagonal $0.25$, all ten nearest).
    \textbf{(g)} ImageNet category centroids across two independent val splits (within $0.71$, across $0.32$). The per-class mean fingerprints themselves are in Fig.~\ref{fig:fig4}b,c; the shared OOD signature is Fig.~\ref{fig:figfp-ood}.}
    \label{fig:figfp-structure}
\end{figure*}

\begin{figure*}
    \centering
    \includegraphics[width=0.8\linewidth]{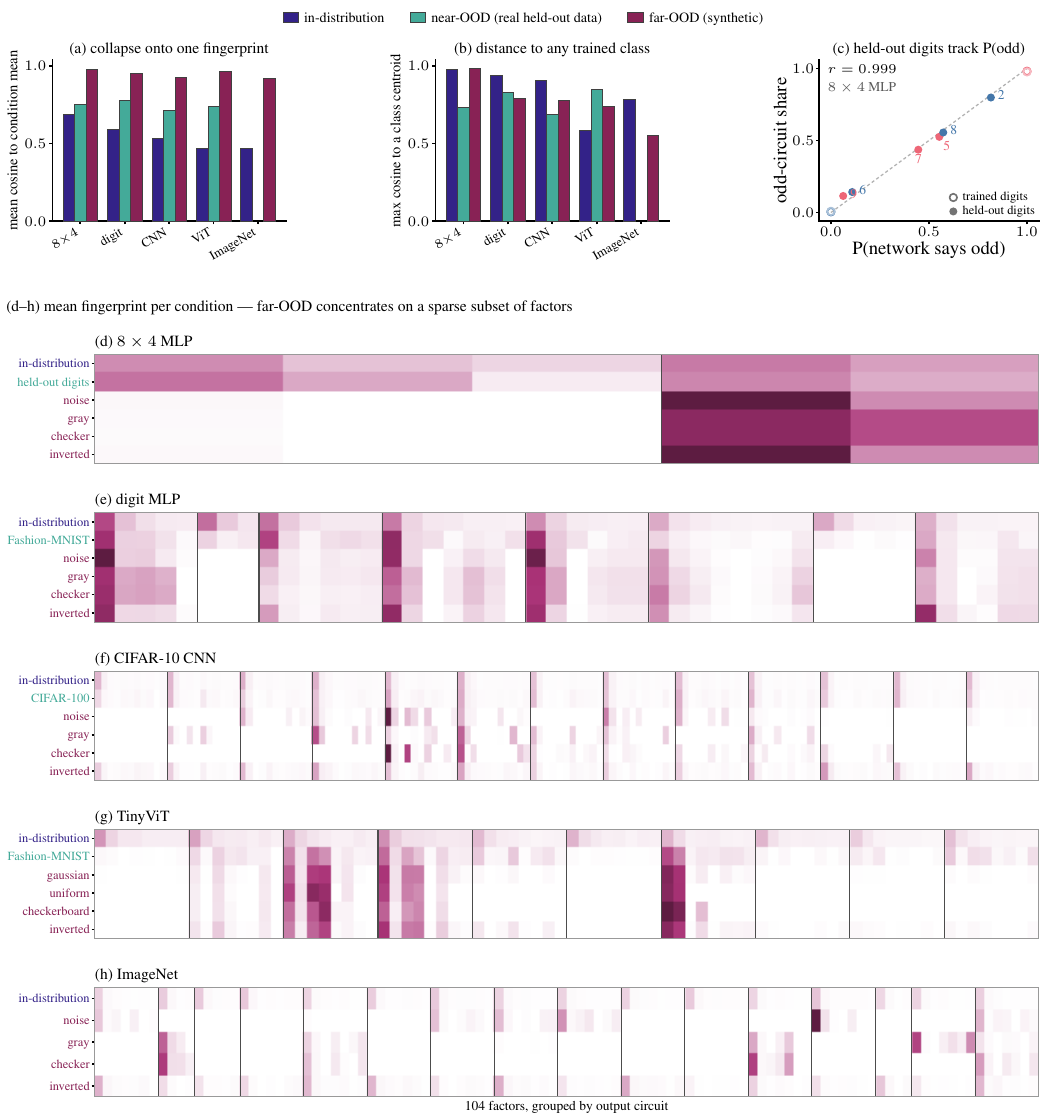}
    \caption{\textbf{Synthetic far-OOD inputs receive nearly identical fingerprints on every model.} \textbf{(a)} How tightly each condition collapses onto one fingerprint (mean cosine of each fingerprint to its condition mean): in-distribution and near-OOD stay spread ($0.47$--$0.78$), while the synthetic far-OOD conditions collapse ($0.92$--$0.98$), on all five models.
    \textbf{(b)} Maximum cosine of each condition's mean fingerprint to a trained-class centroid: in-distribution (the mean of the maximum cosines of about $80$ single in-distribution stimuli) lands on a class ($0.79$--$0.98$; on the TinyViT only $0.59$, below its OOD conditions), near-OOD (real held-out data) still lands among the classes ($0.69$--$0.85$), and far-OOD sits further off than in-distribution on the digit MLP, the CIFAR-10 CNN and the ImageNet SqueezeNet ($0.55$--$0.80$), most clearly on the SqueezeNet ($0.55$), but not on the $8\times4\times2$ MLP, whose synthetic conditions land on a class centroid as closely as in-distribution inputs ($0.98$). No near-OOD condition was evaluated on the SqueezeNet, so its near bars are absent (not zero).
    \textbf{(c)} For the 8$\times$4$\times$2 MLP, the six held-out digits' odd-circuit share tracks the network's own $P(\text{odd})$, not the true parity (Pearson $r=0.999$; open circles are the trained digits).
    \textbf{(d--h)} Mean fingerprint per stimulus condition, one heatmap per model, factors in circuit order: in-distribution spreads across its circuits while the four far-OOD conditions concentrate on a sparse subset of factors.}
    \label{fig:figfp-ood}
\end{figure*}
\fi
\end{document}